\documentclass{article} 
\usepackage{iclr2027_conference,times}

\usepackage{amsmath,amsfonts,bm}

\def\eqref#1{equation~\ref{#1}}

\def\1{\bm{1}}

\DeclareMathAlphabet{\mathsfit}{\encodingdefault}{\sfdefault}{m}{sl}
\SetMathAlphabet{\mathsfit}{bold}{\encodingdefault}{\sfdefault}{bx}{n}

\DeclareMathOperator*{\argmax}{arg\,max}

\usepackage{hyperref}
\usepackage{url}

\usepackage{graphicx}
\usepackage{wrapfig}
\usepackage{subcaption}
\usepackage{booktabs}
\usepackage{multirow}
\usepackage[table]{xcolor}

\usepackage{algorithm}
\usepackage{algpseudocode}

\usepackage{pifont,xcolor} 
\newcommand{\cmark}{\textcolor{green!60!black}{\ding{51}}} 
\newcommand{\xmark}{\textcolor{red}{\ding{55}}} 

\title{Hierarchical Reinforcement Learning \\with Temporally-extended Latent Action World Models}

\author{Dan Haramati$^{1}$ \quad Chandradithya S Jonnalagadda$^{1}$ \quad Akhil Bagaria$^{2}$ \quad George Konidaris$^{1}$\\[4pt]
$^1$Brown University \quad $^2$Amazon\\[2pt]
\texttt{dan\_haramati@brown.edu}
}

\iclrfinalcopy 
\begin{document}

\maketitle
\lhead{Preprint.}

\begin{abstract}
World Models enable counterfactual reasoning and planning but struggle in long horizon tasks because prediction errors compound over the horizon. Temporal abstraction can mitigate these errors by simply requiring fewer consecutive predictions for a given horizon. We propose a Temporally-extended Latent Action World Model (Te-LAWM) and present a hierarchical model-based framework for goal-conditioned reinforcement learning that leverages it to generate subgoals for a value-based model-free policy. Our temporally-extended latent action model learns a multi-step action abstraction, a multi-step dynamics model conditioned on these abstract actions (the Te-LAWM), and a prior policy over the actions within a single objective. Subgoal planning is done by rolling out the prior policy within the Te-LAWM. We study the capabilities of our framework compared to representative model-based and model-free approaches for solving long-horizon tasks. Our approach matches or outperforms baselines in a variety of navigation and manipulation tasks, and does so by a large margin in long-horizon tasks that require stitching. Ablations show that autoregressive subgoal generation allows the agent to stitch together experience from different trajectories, and that temporal action abstraction is essential for scaling world model predictions to long horizons and large action spaces.
\end{abstract}

\section{Introduction}
\label{intro}

World Models~\citep{sutton1991dyna, ha2018recurrent} have long been studied in the context of model-based Reinforcement Learning (RL) for simulating environment interactions useful for sample-efficient policy learning~\citep{pilco, janner2019trust, Hafner2020Dream} and planning~\citep{hafner2019learning, Hansen2022tdmpc, zhoudino}.
However, the benefits of world models for long-horizon tasks have largely not been realized due to the curse of horizon---single-step prediction errors inevitably compound over the horizon, rendering long-term predictions unreliable~\citep{asadi2019combating}.
While improving dynamics models' accuracy is necessary for unlocking their full potential, temporal abstraction offers an orthogonal approach to mitigating compounding errors by simply requiring fewer consecutive predictions.

Hierarchical Goal-Conditioned RL (GCRL)~\citep{klissarov2025discovering, park2026horizon} is one such approach, where high-level modules make temporally-extended predictions that guide shorter-horizon, low-level modules. This structure allows reasoning over longer timescales with fewer iterative steps, reducing compounding error.
What role should planning with world models play in such a hierarchy? We suggest that it is most effective at higher levels of abstraction, where only a few autoregressive predictions are required to propose distant subgoals that can efficiently be achieved by model-free low-level policies.

We introduce an offline GCRL framework that learns a high-level world model used to plan subgoals for a value-based model-free RL policy. We propose Temporally-extended Latent Action World Models (Te-LAWMs) as high-level world models, trained via a latent action modeling objective~\citep{schmidt2024learning, gao2025adaworld}. Our temporally-extended latent action models conveniently learn (1) a temporal action abstraction, (2) a multi-step dynamics model conditioned on these abstract actions (the Te-LAWM) and (3) a prior policy over the abstract actions, within a single objective. Inferring abstract actions from dataset transitions and learning a corresponding policy allows for subgoal planning while remaining within the support of the dataset, which is key when learning from offline data without further environment interaction.

We study the capabilities of our agent compared to representative model-based and model-free approaches for solving long-horizon tasks using OGBench~\citep{ogbench_park2025} navigation and manipulation environments. Our approach matches or outperforms baselines in a variety of settings, and does so by a large margin in long-horizon tasks that require stitching.
A comprehensive ablation study of the temporally-extended world model design space shows that autoregressive subgoal generation allows the agent to stitch together experience from different trajectories, and that temporal action abstraction is essential for scaling world model predictions to long horizons and large action spaces. We analyze the structure of the latent action space and find that the learned prior helps shape the latent actions to be interpretable and more transferable across the state space. 

\vspace{-0.5em}
\begin{figure}[ht]
\begin{center}
\centerline{\includegraphics[width=0.8\textwidth]{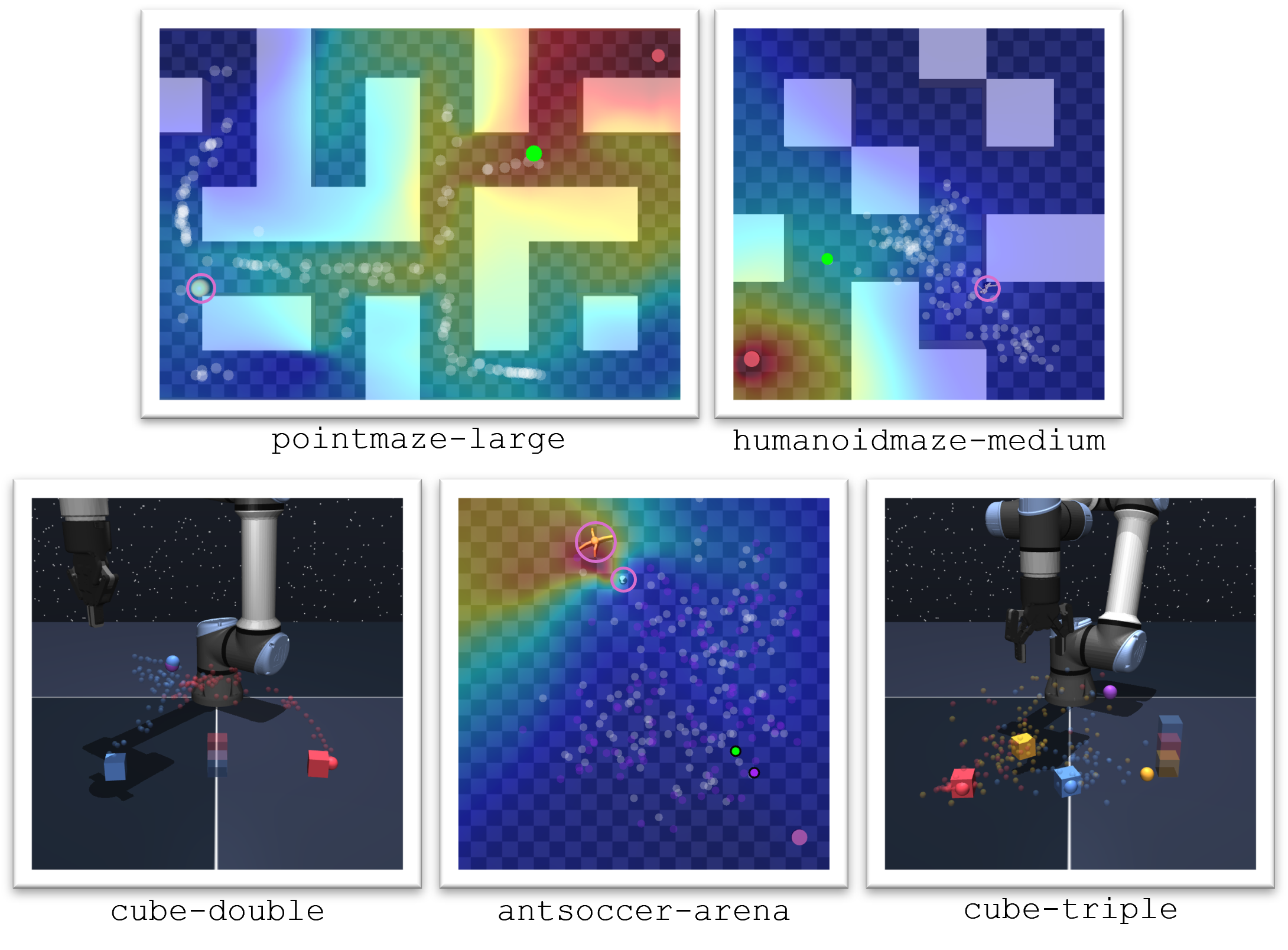}}
\vspace{-2.0em}
\end{center}
\caption{\textbf{Subgoals generated by planning with the Te-LAWM.} \textit{Mazes}: the final goal is represented by a red circle. Candidate subgoals are shown in white, with the selected subgoal in green. The heatmap overlaid on the maze represents a learned goal-conditioned value landscape. \textit{Cube Manipulation}: transparent cubes indicate the final target positions for solid cubes with the same color. Small spheres represent the proposed candidate subgoals, while the enlarged spheres denote the chosen subgoal. The purple enlarged sphere signifies the gripper position in the chosen subgoal. \textit{Antsoccer}: the heatmap represents the goal-conditioned value for the position of the ant conditioned on the position of the ball. Subgoals for the ant are shown in white and for the ball in purple.}
\label{fig:subgoals}
\end{figure}

\vspace{-1.0em}
\section{Background \& Related Work}
\label{bg}

\textbf{Problem Setting (Offline GCRL)}:
GCRL~\citep{kaelbling1993learning} considers a Markov Decision Process $\mathcal{M} = (\mathcal{S}, \mathcal{A}, \mathcal{P}, r, \gamma)$, where $\mathcal{S}$ denotes the state space, $\mathcal{A}$ the action space, $\mathcal{P}: \mathcal{S} \times \mathcal{A} \to \Delta\left(\mathcal{S}\right)$ the environment transition probabilities, $r: \mathcal{S} \times \mathcal{S} \to \mathbb{R}$ the reward function and $\gamma$ the discount factor. We assume the goal space is equal to the state space. We also assume a sparse reward $r(s, g) = -\mathbb{I}\!\left[\delta(s, g) > \varepsilon\right]$, i.e., $0$ when at an environment-defined distance threshold $\varepsilon$ from the goal and $-1$ otherwise. The objective is to learn a policy $\pi: \mathcal{S} \times \mathcal{S} \to \mathcal{A}$ that maximizes the expected discounted return $\mathbb{E}_{\pi}[\sum_{t=0}^{\infty} \gamma^t r_t]$, i.e., learn to reach any state from any other state in the minimum number of timesteps. \textit{Value-based RL} algorithms learn a value function $V^{\pi}: \mathcal{S} \times \mathcal{S} \to \mathbb{R}$ which approximates the expected return, as an intermediate step to producing a policy. \textit{Model-based RL} algorithms approximate $\mathcal{P}$ by learning a dynamics model $d: \mathcal{S} \times \mathcal{A} \to \Delta\left(\mathcal{S}\right)$, also known as a world model, that can be used for policy learning and planning.
Experiments in this work focus on the \textit{offline setting}, where the agent learns from a fixed dataset of state-action trajectories.
Extracting performant goal-reaching policies requires improving over the dataset behavior. The goal-conditioned setting presents an additional challenge:
learning to reach goals from states where no single dataset trajectory contains both, also refered to as \emph{goal stitching}~\citep{ogbench_park2025}.

\textbf{Hierarchical Goal-conditioned Reinforcement Learning} exploits subgoal structure in sequential data to reason across multiple levels of temporal abstraction. Various instantiations of subgoal hierarchies have been proposed for tackling long-horizon tasks including both model-free~\citep{vezhnevets2017feudal, nachum2018data, levylearning, chane2021goal} and model-based~\citep{bagaria2021skill, hafner2022deep} approaches. In the offline setting, HIQL~\citep{park2023hiql} extracts both a low-level and high-level policy from a single value function, HECRL~\citet{haramati2026hierarchical} employ rejection sampling with a subgoal-generating diffusion model while SHARSA~\citep{park2026horizon} and OTA~\citep{ahn2026option} learn a separate high-level value function for subgoal generation. Our work focuses on the subgoal generation mechanism, comparing high-level policies to high-level planning, and thus our framework uses a single value function to extract a low-level policy and plan with a temporally-extended latent action world model.

\textbf{Latent Action Models (LAMs)}: a LAM is a conditional Variational Autoencoder (VAE; ~\citealp{kingma2013auto}, CVAE; ~\citealp{sohn2015learning}) that models the distribution $p(s_{t+1} \mid s_t)$ where $\left(s_t, s_{t+1}\right)$ is a state transition induced by some policy. It is optimized to maximize the evidence lower bound:
\begin{equation*}
\log p(s_{t+1} \mid s_t)
\geq
\mathbb{E}_{q(z \mid s_t,s_{t+1})}
\left[
\log p(s_{t+1} \mid s_t,z)
\right]
-
D_{\mathrm{KL}}
\left[
q(z \mid s_t,s_{t+1})
\;\|\;
p(z \mid s_t)
\right],
\end{equation*}
$z$ denoting the latent variable. Assuming diagonal Gaussian encoder and prior and Gaussian decoder with fixed variance, maximizing the evidence lower bound is equivalent to minimizing the following loss:
\begin{equation*}
\mathcal{L}
=
\left\|
s_{t+1}
-
\hat{s}_{t+1}
\right\|^2
+
D_{\mathrm{KL}}
\left[
\mathcal{N}
\left(\mu^{q}_z,\Sigma^{q}_z\right)
\;\|\;
\mathcal{N}
\left(\mu^{p}_z,\Sigma^{p}_z\right)
\right],
\end{equation*}
where the first term is a reconstruction loss and the second is a KL regularization which can be calculated in closed form.
Given that the evidence $p(s_{t+1} \mid s_t)$ models state transitions, the approximate posterior (encoder) $q(z \mid s_t,s_{t+1})$ can be interpreted as an \textit{inverse dynamics model} (infers the action that led from $s_t$ to $s_{t+1}$), the likelihood (decoder) $p(s_{t+1} \mid s_t,z)$ as a \textit{forward dynamics model} and the latent variable $z$ as an action---hence the term \textit{latent action}. To drive $z$ to behave as a latent action and not simply compress $s_{t+1}$, strong latent space regularization is applied via vector quantization (discrete $z$;~\citealp{schmidt2024learning}) or KL penalties (continuous $z$;~\citealp{gao2025adaworld}).
Latent actions allow training on more abundant action-free data~\citep{bruce2024genie, ye2025latent} and can facilitate cross-embodiment transfer~\citep{bu2025univla}. Compared to the above single-step LAMs, we propose a \emph{temporally-extended} LAM. Variants of multi-step LAMs have been studied in non-goal-conditioned offline settings~\citep{mandlekar2020iris, li2022hierarchical}. Compared to our framework, these use a fixed latent action prior and either employ complex planning procedures or do not perform multi-step autoregressive planning.

\textbf{Temporally-extended World Models for Sequential Decision-making} aim to mitigate compounding errors in long-horizon autoregressive predictions. A straightforward design conditions directly on action sequences~\citep{asadi2019combating, park2026scalable} while others condition on learned embeddings thereof~\citep{shi2022skillbased, zhang2026hierarchical}, options~\citep{sutton2023reward, rodriguez-sanchez2024learning} and representations inferred from action-free multi-step state transitions~\citep{li2022hierarchical, chitnis2024iql, zhou2026hierarchical}. Our Te-LAWM belongs to the latter category and we compare to other approaches in Sec.~\ref{exp:ablation}. \citet{gumbsch2024learning} propose adaptive-timescale world models that predict dynamics context switches. Other classes of variable-timescale world models include graph-based models~\citep{bagaria2025intrinsically}, policy-dependent generative models of discounted future state occupancy~\citep{janner2020gamma, farebrother2026compositional, dashora2026recursive} and horizon-conditioned world models~\citep{chung2026offline}. Our model is trained on fixed-horizon targets and, similar to single-step world models, makes variable-timescale predictions via autoregressive composition.

See App.~\ref{apdx:related} for extended related work.

\section{Temporally-extended Latent Action World Models}
\label{method}

Long-horizon tasks present significant learning challenges rooted in compounding error. This limits both single-step world models and value functions, which rely on composing their own predictions to reason over longer horizons. This property is also what enables composing different behavior segments to produce new ones, i.e., stitching.
We seek to obtain the benefits of model-based stitching and planning while mitigating compounding errors via temporal abstraction. How to design effective temporally-extended world models suitable for planning and how these should be used by an agent, remains an open question.

\begin{figure}[t!]
\begin{center}
\centerline{\includegraphics[width=0.60\textwidth]{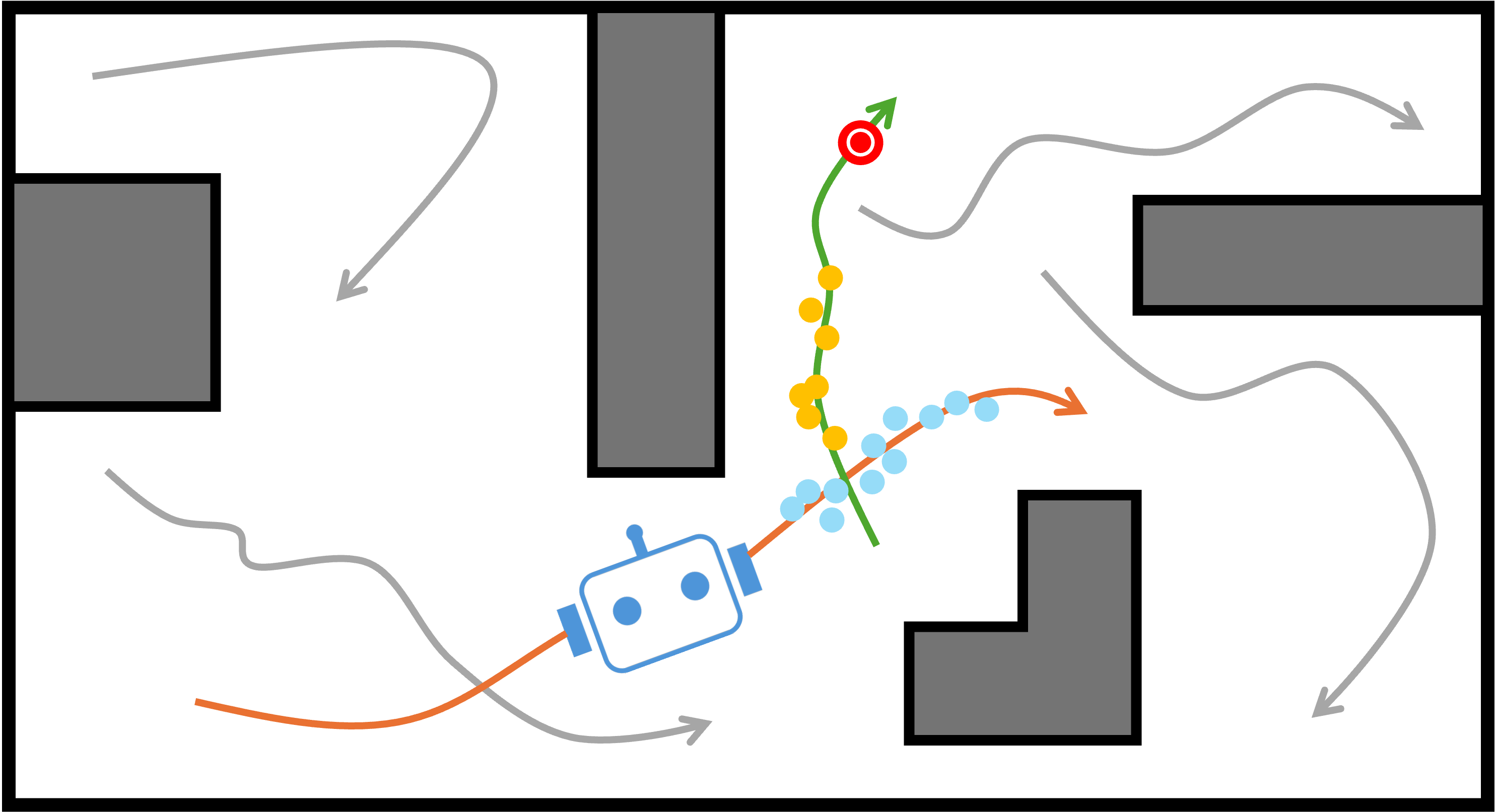}}
\vspace{-1em}
\end{center}
\caption{\textbf{Subgoal Stitching.} Curved arrows represent trajectories in the offline dataset. Blue circles denote subgoals sampled from future states within the same dataset trajectory the agent is traversing. Yellow circles denote subgoals from states not observed within the same trajectory, that lead to the goal (red concentric circles). Generating them from the agent's current state requires composing future state predictions from different dataset trajectories.}
\label{fig:subgoal_stitching_abs}
\end{figure}

While goal-conditioned value functions can provide a useful estimate of state-goal distances, they may be less effective for extracting policies for distant goals, where discounting and approximation error obscures low-level action advantages. This has motivated extracting policies as well as subgoals for those policies using a single value function in both hierarchical~\citep{park2023hiql} and flat~\citep{zhou2026flattening} offline GCRL methods.
We present a hierarchical framework that leverages a temporally-extended world model to generate subgoals for a low-level value-based agent. Compared to previous methods, our model-based approach enables stitching on the high level, i.e., ``subgoal stitching" (see Fig.~\ref{fig:subgoal_stitching_abs} and~\ref{fig:subgoal_stitching}). We describe our world model design and its role in our proposed framework in the following.

\subsection{The Temporally-extended Latent Action World Model}
\label{method:telam}

The Te-LAWM is simply the dynamics model component of a LAM (see Section~\ref{bg}) which is trained on multi-step next state transitions $\left(s_t, s_{t+K}\right)$ rather than single timestep transitions $\left(s_t, s_{t+1}\right)$, for some fixed $K$. The temporally-extended LAM is comprised of a multi-step inverse dynamics model $I_{\theta}\left(s_t, s_{t+K}\right) \to \left(\mu^{I_{\theta}}_z,\Sigma^{I_{\theta}}_z\right)$, a multi-step forward dynamics model $D_{\theta}\left(s_t, z\right) \to \hat{s}_{t+K}$ and a learned prior $P_{\theta}\left(s_t\right) \to \left(\mu^{P_{\theta}}_z,\Sigma^{P_{\theta}}_z\right)$  over the latent actions $z$. We are interested in continuous control and thus use continuous latent actions. The model is optimized to minimize the following loss:
\begin{equation*}
\mathcal{L}_{\theta}
=
\left\|
s_{t+K}
-
D_{\theta}
\left(
s_t,
z
\right)
\right\|^2
+
\beta \cdot
D_{\mathrm{KL}}
\left[
\mathcal{N}
\left(\mu^{I_{\theta}}_z,\Sigma^{I_{\theta}}_z\right)
\;\|\;
\mathcal{N}
\left(\mu^{P_{\theta}}_z,\Sigma^{P_{\theta}}_z\right)
\right].
\end{equation*}
The first term is the forward dynamics prediction loss given the latent action sampled from the inverse dynamics model $z \sim \mathcal{N}\left(\mu^{I_{\theta}}_z,\Sigma^{I_{\theta}}_z\right)$. The second term weighted by a hyperparameter $\beta$ (following the $\beta$-VAE formulation~\citep{higgins2017betavae}), regularizes the latent space to contain less information about $s_{t+K}$ ($P_{\theta}$ is only a function of $s_t$) such that it behaves as a latent action and does not simply compress $s_{t+K}$. Our choice of a learned per-state prior as opposed to the commonly used standard prior $z \sim \mathcal{N}\left(0,I\right)$ conveniently serves another key role---a policy over the latent actions. After training, we discard $I_{\theta}$ and remain with our Te-LAWM $D_{\theta}$ and the latent action policy $P_{\theta}$ for downstream sequential decision-making.

\begin{figure}[!t]
\begin{center}
\centerline{\includegraphics[width=0.85\textwidth]{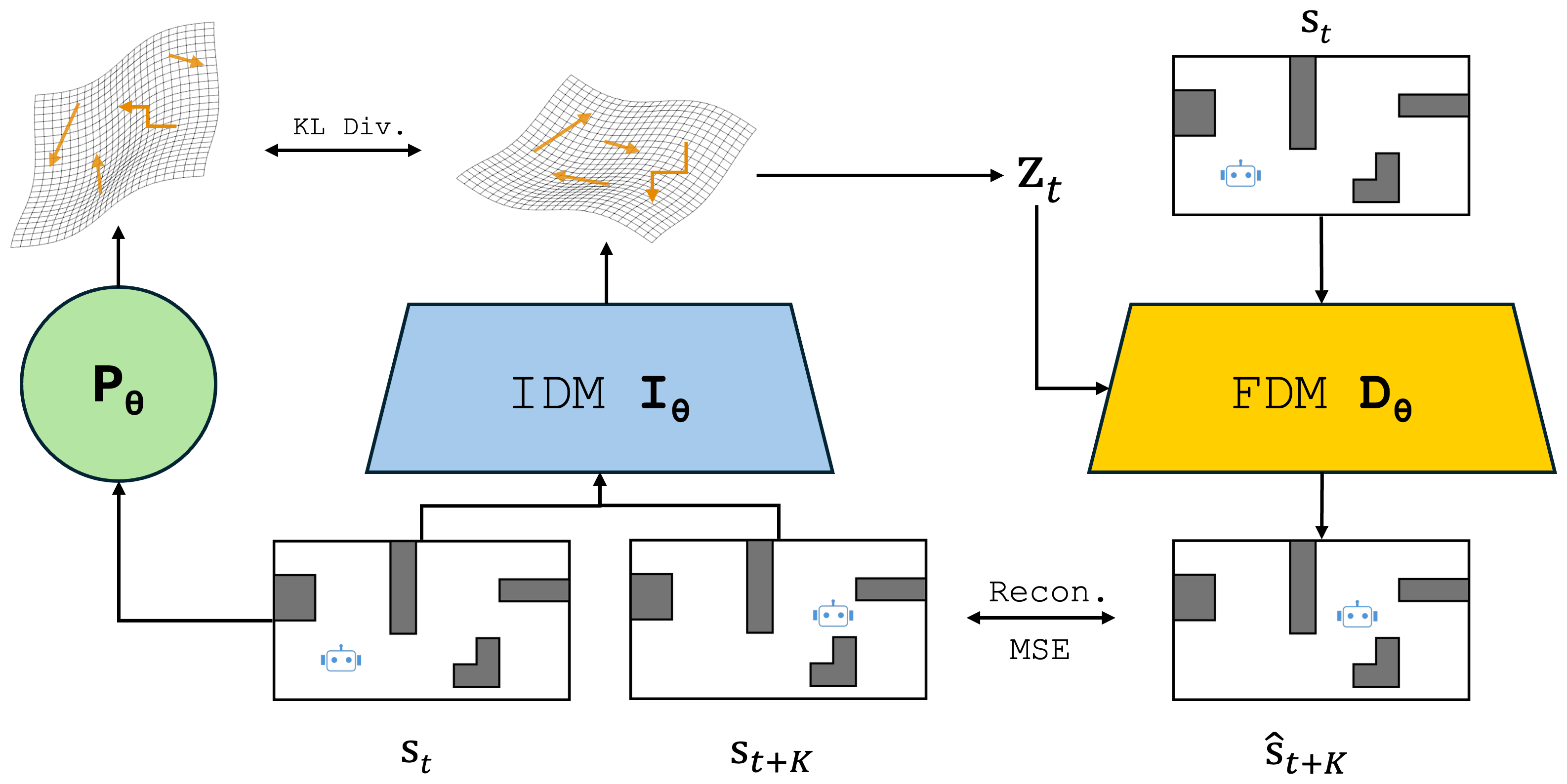}}
\vspace{-2em}
\end{center}
\caption{\textbf{Temporally-extended Latent Action World Model.} The Inverse Dynamics Model (IDM) $I_\theta$ predicts a latent action $z_t$ describing the temporally-extended transition between the current state $s_t$ and a multi-step future state $s_{t+K}$. The Forward Dynamics Model (FDM) $D_\theta$ then predicts the result of applying the latent action in the current state to reconstruct $s_{t+K}$. Concurrently, a state-conditioned prior (policy) is trained to regularize the latent action space. All components are optimized jointly using a combined loss objective comprising an MSE $s_{t+K}$ reconstruction loss and a $\beta$-weighted KL divergence between the outputs of the IDM and the prior.}
\label{fig:telawm}
\end{figure}

\subsection{Hierarchical Reinforcement Learning with Te-LAWMs}
\label{method:hrl}

The Te-LAWM $D_{\theta}: \mathcal{S} \times \mathcal{Z} \to \mathcal{S}$ coupled with the latent action policy $P_{\theta}: \mathcal{S} \to \mathcal{P}\left(\mathcal{Z}\right)$ trained on offline trajectories capture the dataset $K$-step-next-state distribution. These enable planning for future states while remaining within the support of the offline dataset. We present a hierarchical framework where the Te-LAWM facilitates high-level subgoal planning for a low-level value-based GCRL agent, consisting of a policy $\pi_{\phi}: \mathcal{S} \times \mathcal{G} \to \mathcal{A}$ and value function $V_{\phi}: \mathcal{S} \times \mathcal{G} \to \mathbb{R}$. We leverage the fact that in our setting $-V_{\phi}$ approximates an asymmetric discounted timestep distance between states~\citep{wang2023optimal} for subgoal planning. Our framework is modular---the levels of the hierarchy are trained separately and are only related by the offline datasets they were trained on. They are composed at test time in the following manner: (1) $N$ skip-state trajectories of length $d$, $\left(s_t, s_{t+K}, s_{t+2K} \dots, s_{t+dK}\right)_{i=1}^N$, are generated by autoregressively rolling out latent actions sampled from $P_{\theta}$. (2) Given a goal $g$, the trajectories are scored based on the final state using the value function $i^* \leftarrow \arg\max_{i} V_{\phi}\left(s_{t+dK}^i, g\right)$, and a future state from that trajectory is set as a subgoal $\tilde g$; (3) The low-level policy conditioned on $\tilde{g}$, $\pi_{\phi}\left(s_t, \tilde{g}\right)$, is executed until either reaching the subgoal (measured by a threshold on the value $V_{\phi}\left(s_t, \tilde{g}\right)$) or after a timeout period $T_{sg}$. Steps (1)-(3) are repeated until the agent reaches the goal vicinity (measured by a threshold on the value $V_{\phi}\left(s_t, g\right)$), after which the subgoal is set to the final goal $g$. See Alg.~\ref{alg} (App.) for pseudo-code format and Fig.~\ref{fig:subgoals} for visualization of generated subgoals in our experiment environment suite.\\
Note that compared to standard LAMs, our framework does not require mapping latent actions to the original action space for sequential decision-making since they are solely used as a control interface for generating subgoal states.
That said, latent actions constitute a natural interface for model-based subgoal generation, as the effects of a latent action remain mostly consistent across the state space~\citep{gao2025adaworld}. We present qualitative empirical analysis of this property in Sec.~\ref{exp:analysis}.

\section{Experiments}
\label{exp}

Our experiments are designed to study the capabilities and limitations of model-based and model-free approaches as well as their interplay in a hierarchical system for solving long-horizon tasks. The core aspects we seek to shed light on are:
(1) our framework's performance on long-horizon goal-conditioned tasks compared to baselines;
(2) whether planning with the Te-LAWM can reliably perform goal stitching;
(3) key choices in the design of our temporally-extended world model.

\textbf{Environments and Datasets}: We evaluate our framework and baselines on navigation and manipulation OGBench~\citep{ogbench_park2025} environments and datasets in an offline goal-conditioned setting with sparse rewards and termination signals. We refer to the pairing of environment-dataset as a task. \textit{Navigation}: requires learning both low-level locomotion and high-level navigation behaviors. They vary in $3$ ways---maze size, embodiment and dataset trajectory length (compared to \texttt{navigate}, \texttt{stitch} datasets contain significantly shorter trajectories). This allows studying how methods scale with respect to horizon, state-action dimensionality and goal stitching respectively. \textit{Manipulation}: requires learning manipulation of various objects (cubes, buttons, sliding drawer/window) to goal configurations. They vary in $2$ ways---number of objects and dataset collection policies (\texttt{play} and \texttt{noisy}). This allows studying how methods scale with respect to horizon and goal stitching as well as the effects of dataset coverage respectively.
We train agents for $1M$ gradient steps with a batch size of $1024$ and report mean and standard deviation of success rates of the final checkpoint across $5$ seeds for all experiments.

\begin{figure}[!t]
\begin{center}
\centerline{\includegraphics[width=0.85\textwidth]{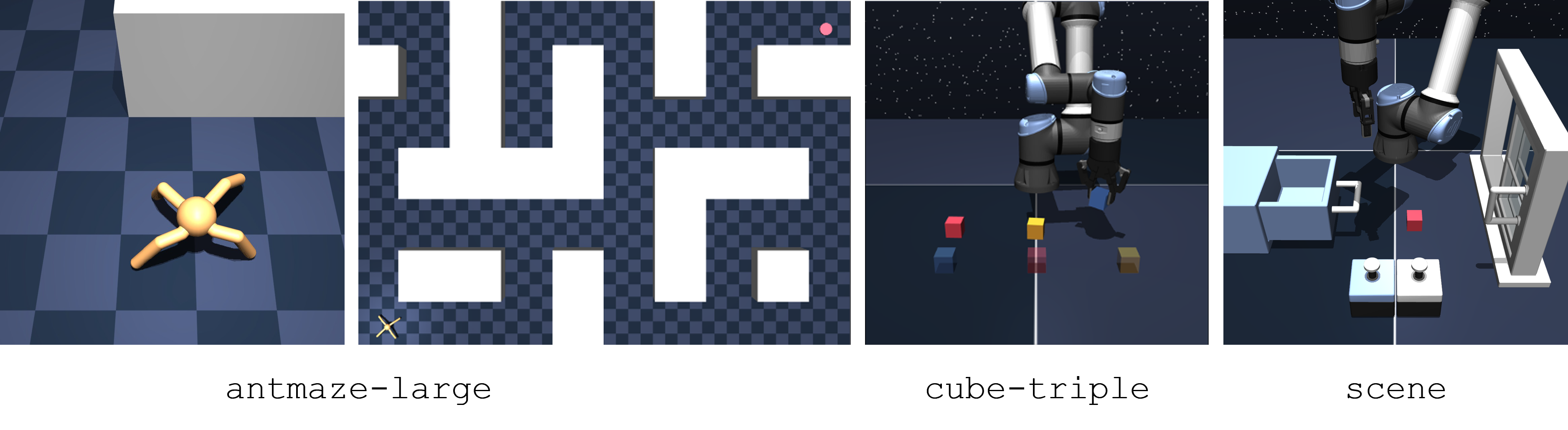}}
\vspace{-2.5em}
\end{center}
\caption{\textbf{Environments}. Representative environments from our evaluation suite.}
\label{fig:envs}
\end{figure}

\textbf{Implementation and Baselines}: We design our baselines to represent related offline GCRL approaches while sharing as many components across methods as possible, for a principled comparison that isolates the key aspects of interest from potential confounding factors. Specifically:
(1) value functions are trained once per seed and are shared across all methods, which use them in different capacities;
(2) all modules (e.g., policies, value functions, dynamics models) are implemented with the same MLP architecture;
(3) all modules operate directly on the observation space.
Thus, \textit{names of baselines reflect the methods which they are inspired by and are not necessarily an exact implementation of the original}. We briefly present them here and provide further implementation details and hyperparameters in App.~\ref{apdx:impl}.

\textbf{IQL}: a goal-conditioned variant of Implicit Q-Learning~\citep{kostrikov2022offline}. It learns both a value function and a Q-function trained independently from a policy. The policy is extracted via a DDPG+BC-style~\citep{fujimoto2021minimalist} loss. The IQL value functions are trained once per seed and shared across all baselines.
\textbf{TD-MPC}: planning with a learned single-step world model using MPPI~\citep{williams2015model} initialized with actions from a prior policy. The IQL value function is used for trajectory scoring and the IQL policy serves as the prior. This method is based on IQL-TD-MPC~\citep{chitnis2024iql} which introduces an offline variant of TD-MPC~\citep{Hansen2022tdmpc}.
\textbf{SAW}:~\citet{zhou2026flattening} distill a hierarchical policy into a single network by bootstrapping predictions from a short-horizon subgoal policy. The IQL value function is used to extract this flat policy via AWR~\citep{peng2019advantage}.
\textbf{HIQL}: an agent based on Hierarchical IQL~\citep{park2023hiql} which extracts both a high-level and a low-level policy from an IQL value function. 
\textbf{SD}: Subgoal Diffuser generates subgoals with a goal-conditioned diffusion model. The IQL value function is used to score candidates and the IQL policy for low-level action execution.
\textbf{Te-LAWM (ours)}: the Temporally-extended Latent Action World Model paired with an IQL agent, including both value function for subgoal selection and low-level policy for action execution.

Table~\ref{tab:method_comparison} compares these methods across aspects of interest to our study. IQL serves as the flat, model-free baseline and provides the base components for the other methods, as described above. TD-MPC represents low-level planning, and comparing it with Te-LAWM contrasts planning with world models at different temporal scales. SAW distills a hierarchical policy into a flat agent, isolating the role of explicit subgoal generation. HIQL generates subgoals with a model-free policy rather than test-time planning, which isolates the contribution of subgoal planning. Finally, SD plans with a diffusion-based, goal-conditioned world model, in contrast to the goal-agnostic world model of Te-LAWM. Together, these baselines span representative offline GCRL approaches, each isolating distinct components of our framework.

\begin{table}[ht]
\centering
\caption{\textbf{Comparison of algorithmic aspects across Te-LAWM and baselines}.}
\vspace{-0.8em}
\label{tab:method_comparison}
\scalebox{0.82}
{
\begin{tabular}{lcccccc}
\toprule
Attribute & IQL & TD-MPC & SAW & HIQL & SD & Te-LAWM (ours) \\
\midrule
\textit{Model-based}                   & \xmark & \cmark & \xmark & \xmark & \cmark & \cmark \\
\textit{Hierarchical}                  & \xmark & \xmark & \xmark & \cmark & \cmark & \cmark \\
\textit{Goal-agnostic Subgoal Module}         & -      & -      & -      & \xmark & \xmark & \cmark \\
\textit{Test-time Subgoal Selection} & -      & -      & -      & \xmark & \cmark & \cmark \\
\textit{Test-time Forward Passes}      & $1$ & $1 + \frac{H \times I_{mppi}}{T_{replan}}$ & $1$ & $1 + \frac{1}{T_{replan}}$ & $1 + \frac{N_{denoise}+1}{T_{replan}}$ & $1 + \frac{N_{step}+1}{T_{replan}}$ \\
\bottomrule
\end{tabular}
}
\end{table}

\subsection{Main Results}
\label{exp:main}

\begin{figure}[t!]
\begin{center}
\vspace{-1.0em}
\centerline{\includegraphics[width=0.95\textwidth]{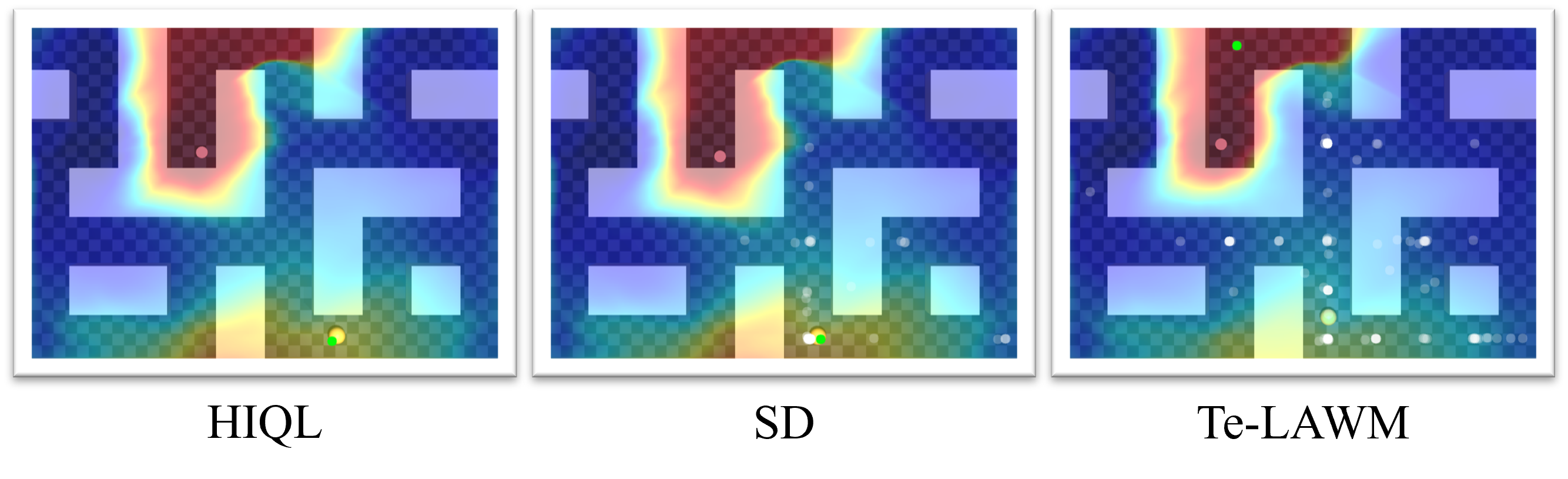}}
\vspace{-2.5em}
\end{center}
\caption{\textbf{Subgoal Generation Comparison}; \texttt{pointmaze-large-stitch-v0}. The images contrast the subgoal candidates produced by each hierarchical method. The heatmap overlaid on the maze represents a learned goal-conditioned value landscape for the goal point in red. HIQL produces a single subgoal. SD and Te-LAWM capture a distribution over subgoals (white points) and select the one with the highest value (green point). SD is limited by the in-trajectory future states present in the \texttt{stitch} dataset while Te-LAWM stitches dataset trajectories to produce more distant subgoals that allow the agent to progress towards the goal.}
\label{fig:subgoal_stitching}
\end{figure}

The main results are presented in Tab.~\ref{tab:main}. Te-LAWM outperforms or matches all baselines on our task suite.
\textbf{Long-horizon reasoning and goal stitching}: hierarchical methods generally perform better than flat methods on navigation tasks. Notably, Te-LAWM surpasses other approaches by a significant margin in the \texttt{maze-large-stitch} tasks. We attribute this to the world model's ability to imagine subgoals outside of the dataset future state distribution by stitching subgoals via autoregressive prediction (see example in Fig.~\ref{fig:subgoal_stitching}).
\textbf{World model goal-conditioning}: SD differs from Te-LAWM in the subgoal-generating model---it uses a goal-conditioned diffusion model in contrast to a non-goal-conditioned VAE. It performs worse in navigation and comparable in manipulation. In the navigation tasks we observe generalization failures where SD produces subgoals towards the goal that disregard the wall positions (i.e., subgoals are not compatible with the temporal distance in the dataset; see App. Fig.~\ref{fig:subgoal_failures_antmaze}).
\textbf{In-distribution planning}: The flat IQL and TD-MPC perform similarly on navigation but differ in manipulation tasks. Interestingly, the model-based TD-MPC improves performance on \texttt{noisy} datasets but degrades it on \texttt{play} datasets. This may be explained by TD-MPC's reliance on good state-action coverage since planned actions can steer away from the support of the dataset, especially for longer rollouts. We observe similar failure modes in the maze environments where the agent plans trajectories that intersect with the walls (see App. Fig.~\ref{fig:subgoal_failures_antmaze}). The model-based Te-LAWM on the other hand, suffers less from this problem since it makes fewer autoregressive predictions and captures the dataset distribution via the learned latent actions and policy. See App.~\ref{apdx:res:datasize} for a study on the effects of varying dataset size on performance.

\begin{table}[th!]
  \caption{
  \textbf{Main Results.}
  Success rates averaged across $5$ seeds. See App.~\ref{apdx:impl} for method implementation details. Best results up to a standard deviation are highlighted in \textbf{bold}.
  }
  \label{tab:main}
  \centering
  \scalebox{0.70}
  {
  \begin{tabular}{lllllllll}
  \toprule
  \textbf{Environment} & \textbf{Dataset} & \textbf{IQL} & \textbf{TD-MPC} & \textbf{SAW} & \textbf{HIQL} & \textbf{SD} & \textbf{Te-LAWM} \\
  \midrule
  
    \multirow[c]{4.5}{*}{\texttt{pointmaze}} 
    & \texttt{pointmaze-medium-navigate-v0} & 83 {\tiny $\pm$ 7} & 86 {\tiny $\pm$ 5} & 94 {\tiny $\pm$ 3} & \textbf{97} {\tiny $\pm$ 2} & \textbf{99} {\tiny $\pm$ 1} & \textbf{99} {\tiny $\pm$ 1}\\
    & \texttt{pointmaze-large-navigate-v0} & 58 {\tiny $\pm$ 3} & 64 {\tiny $\pm$ 4} & \textbf{96} {\tiny $\pm$ 4} & \textbf{98} {\tiny $\pm$ 2} & 95 {\tiny $\pm$ 2} & \textbf{99} {\tiny $\pm$ 1}\\
    \cmidrule{2-8}
    & \texttt{pointmaze-medium-stitch-v0} & 46 {\tiny $\pm$ 14} & 59 {\tiny $\pm$ 17} & 74 {\tiny $\pm$ 9} & \textbf{95} {\tiny $\pm$ 3} & \textbf{99} {\tiny $\pm$ 1} & \textbf{98} {\tiny $\pm$ 2}\\
    & \texttt{pointmaze-large-stitch-v0} & 27 {\tiny $\pm$ 10} & 27 {\tiny $\pm$ 9} & 13 {\tiny $\pm$ 5} & 33 {\tiny $\pm$ 8} & 35 {\tiny $\pm$ 7} & \textbf{84} {\tiny $\pm$ 5}\\
    \cmidrule{1-8}
    
    \multirow[c]{4.5}{*}{\texttt{antmaze}} 
    & \texttt{antmaze-medium-navigate-v0} & 67 {\tiny $\pm$ 4} & 59 {\tiny $\pm$ 4} & \textbf{93} {\tiny $\pm$ 4} & \textbf{95} {\tiny $\pm$ 3} & 80 {\tiny $\pm$ 5} & \textbf{94} {\tiny $\pm$ 7}\\
    & \texttt{antmaze-large-navigate-v0} & 50 {\tiny $\pm$ 9} & 44 {\tiny $\pm$ 9} & 42 {\tiny $\pm$ 5} & 75 {\tiny $\pm$ 5} & 57 {\tiny $\pm$ 14} & \textbf{82} {\tiny $\pm$ 5}\\
    \cmidrule{2-8}
    & \texttt{antmaze-medium-stitch-v0} & 41 {\tiny $\pm$ 9} & 45 {\tiny $\pm$ 3} & \textbf{87} {\tiny $\pm$ 7} & \textbf{87} {\tiny $\pm$ 4} & 75 {\tiny $\pm$ 3} & \textbf{88} {\tiny $\pm$ 7}\\
    & \texttt{antmaze-large-stitch-v0} & 46 {\tiny $\pm$ 9} & 36 {\tiny $\pm$ 7} & 19 {\tiny $\pm$ 3} & 79 {\tiny $\pm$ 6} & 59 {\tiny $\pm$ 4} & \textbf{91} {\tiny $\pm$ 2}\\
    \cmidrule{1-8}
    
    \multirow[c]{4.5}{*}{\texttt{humanoidmaze}} 
    & \texttt{humanoidmaze-medium-navigate-v0} & 55 {\tiny $\pm$ 1} & 57 {\tiny $\pm$ 1} & 46 {\tiny $\pm$ 7} & \textbf{96} {\tiny $\pm$ 3} & 53 {\tiny $\pm$ 4} & \textbf{97} {\tiny $\pm$ 2}\\
    & \texttt{humanoidmaze-large-navigate-v0} & 61 {\tiny $\pm$ 6} & 60 {\tiny $\pm$ 5} & 2 {\tiny $\pm$ 2} & 59 {\tiny $\pm$ 3} & 34 {\tiny $\pm$ 3} & \textbf{85} {\tiny $\pm$ 3}\\
    \cmidrule{2-8}
    & \texttt{humanoidmaze-medium-stitch-v0} & 52 {\tiny $\pm$ 9} & 52 {\tiny $\pm$ 2} & 48 {\tiny $\pm$ 6} & \textbf{95} {\tiny $\pm$ 2} & 57 {\tiny $\pm$ 1} & \textbf{97} {\tiny $\pm$ 2}\\
    & \texttt{humanoidmaze-large-stitch-v0} & 21 {\tiny $\pm$ 6} & 25 {\tiny $\pm$ 5} & 3 {\tiny $\pm$ 1} & 30 {\tiny $\pm$ 4} & 31 {\tiny $\pm$ 3} & \textbf{50} {\tiny $\pm$ 3}\\
    \cmidrule{1-8}

    \multirow[c]{3}{*}{\texttt{antsoccer}} 
    & \texttt{antsoccer-arena-navigate-v0} & \textbf{89} {\tiny $\pm$ 3} & \textbf{89} {\tiny $\pm$ 3} & 34 {\tiny $\pm$ 2} & \textbf{87} {\tiny $\pm$ 4} & \textbf{89} {\tiny $\pm$ 2} & \textbf{91} {\tiny $\pm$ 4}\\
    & \texttt{antsoccer-arena-stitch-v0} & \textbf{46} {\tiny $\pm$ 7} & \textbf{52} {\tiny $\pm$ 13} & 6 {\tiny $\pm$ 1} & \textbf{45} {\tiny $\pm$ 8} & \textbf{44} {\tiny $\pm$ 3} & \textbf{44} {\tiny $\pm$ 7}\\
    & \texttt{antsoccer-medium-navigate-v0} & 23 {\tiny $\pm$ 4} & 20 {\tiny $\pm$ 2} & 7 {\tiny $\pm$ 4} & 27 {\tiny $\pm$ 4} & 18 {\tiny $\pm$ 5} & \textbf{34} {\tiny $\pm$ 4}\\
    \cmidrule{1-8}
    
    \multirow[c]{6.5}{*}{\texttt{cube}} 
    & \texttt{cube-single-play-v0} & 89 {\tiny $\pm$ 3} & 60 {\tiny $\pm$ 6} & 81 {\tiny $\pm$ 6} & \textbf{91} {\tiny $\pm$ 3} & \textbf{93} {\tiny $\pm$ 2} & \textbf{94} {\tiny $\pm$ 3}\\
    & \texttt{cube-double-play-v0} & 76 {\tiny $\pm$ 4} & 32 {\tiny $\pm$ 7} & 54 {\tiny $\pm$ 5} & 60 {\tiny $\pm$ 2} & \textbf{85} {\tiny $\pm$ 5} & 73 {\tiny $\pm$ 6}\\
    & \texttt{cube-triple-play-v0} & 10 {\tiny $\pm$ 4} & 6 {\tiny $\pm$ 3} & 9 {\tiny $\pm$ 5} & 16 {\tiny $\pm$ 4} & \textbf{23} {\tiny $\pm$ 6} & 15 {\tiny $\pm$ 6}\\
    \cmidrule{2-8}
    & \texttt{cube-single-noisy-v0} & \textbf{99} {\tiny $\pm$ 1} & \textbf{100} {\tiny $\pm$ 0} & \textbf{99} {\tiny $\pm$ 1} & \textbf{99} {\tiny $\pm$ 1} & \textbf{99} {\tiny $\pm$ 1} & \textbf{99} {\tiny $\pm$ 1}\\
    & \texttt{cube-double-noisy-v0} & \textbf{97} {\tiny $\pm$ 2} & \textbf{97} {\tiny $\pm$ 2} & 84 {\tiny $\pm$ 2} & 89 {\tiny $\pm$ 4} & \textbf{97} {\tiny $\pm$ 2} & \textbf{95} {\tiny $\pm$ 2}\\
    & \texttt{cube-triple-noisy-v0} & 43 {\tiny $\pm$ 4} & \textbf{58} {\tiny $\pm$ 8} & 43 {\tiny $\pm$ 3} & 43 {\tiny $\pm$ 4} & \textbf{54} {\tiny $\pm$ 4} & \textbf{56} {\tiny $\pm$ 4}\\
    \cmidrule{1-8}
    
    \multirow[c]{2.5}{*}{\texttt{scene}} 
    & \texttt{scene-play-v0} & 58 {\tiny $\pm$ 2} & 53 {\tiny $\pm$ 4} & 57 {\tiny $\pm$ 3} & 53 {\tiny $\pm$ 8} & \textbf{61} {\tiny $\pm$ 5} & \textbf{66} {\tiny $\pm$ 5}\\
    \cmidrule{2-8}
    & \texttt{scene-noisy-v0} & 48 {\tiny $\pm$ 5} & \textbf{57} {\tiny $\pm$ 3} & \textbf{55} {\tiny $\pm$ 3} & 50 {\tiny $\pm$ 2} & \textbf{53} {\tiny $\pm$ 8} & \textbf{53} {\tiny $\pm$ 4}\\

  \bottomrule
  \end{tabular}
    }
\end{table}

\subsection{Ablation Study}
\label{exp:ablation}

We ablate the key aspects of our approach, namely: (1) temporal action abstraction; (2) our method for learning that abstraction; (3) autoregressive subgoal prediction; (4) the learned latent action prior. To this end we design the following methods, respectively: (1) \textit{Action Chunk World Model (ACWM)}---a multi-step dynamics model conditioned on action chunks paired with an action-chunk diffusion policy for planning; (2a) \textit{Latent Action Chunk World Model (LACWM)}---a multi-step dynamics model conditioned on latent representations of action chunks from a CVAE (conditioned on the current state), with a learned prior for planning; (2b) \textit{Action-cond}---the Te-LAWM which encodes the action chunk instead of $s_{t+K}$ (decoder target remains $s_{t+K}$); (3) \textit{Single-step}---the Te-LAWM with a single prediction step for subgoal generation. (4) \textit{Fixed Prior}---the Te-LAWM with a Normal latent action prior. The method implementations follow the same design principles as our baselines (details in App.~\ref{apdx:impl}). Tab.~\ref{tab:ablation} presents the results.
\textbf{Action abstraction}: ACWM severely degrades with increased action chunk dimensionality, aligned with the findings of~\citet{park2026scalable}. LACWM learns compressed representations of action chunks through reconstruction and degrades more gracefully. Action-cond performs similarly to Te-LAWM. This trend emphasizes the significance of the temporal action abstractions, in particular those learned via dynamics prediction.
\textbf{Goal stitching}: Single-step performs worse than Te-LAWM on \texttt{stitch} tasks, which highlights the role of autoregressive subgoal prediction for goal stitching.
\textbf{Latent-action prior}: Fixed Prior performs mostly on par with Te-LAWM. We hypothesize that the dynamics model compensates for the prior being less expressive, potentially entangling the roles of the latent action and the dynamics model. We further study the learned prior's role in the following section.\\
Compared to the ablation variants, Te-LAWM is simpler in that it does not require action-labeled data nor a separate dynamics model and is trained with a single objective.

\begin{table}[t!h]
  \caption{
  \textbf{Ablation Results.}
  Success rates averaged across $5$ seeds. See Sec.~\ref{apdx:impl} for method implementation details. Best results up to a standard deviation are highlighted in \textbf{bold}.
  }
  \label{tab:ablation}
  \centering
  \scalebox{0.70}
  {
  \begin{tabular}{llllllll}
  \toprule
  \textbf{Environment} & \textbf{Dataset} & \textbf{ACWM} & \textbf{LACWM} & \textbf{Action-cond} & \textbf{Single-step} & \textbf{Fixed Prior} & \textbf{Te-LAWM} \\
  \midrule

    \multirow[c]{4.5}{*}{\texttt{pointmaze}}
    & \texttt{medium-navigate-v0} & \textbf{100} {\tiny $\pm$ 0} & \textbf{100} {\tiny $\pm$ 1} & \textbf{92} {\tiny $\pm$ 8} & \textbf{99} {\tiny $\pm$ 1} & \textbf{99} {\tiny $\pm$ 1} & \textbf{99} {\tiny $\pm$ 1}\\
    & \texttt{large-navigate-v0} & \textbf{97} {\tiny $\pm$ 2} & 97 {\tiny $\pm$ 1} & \textbf{95} {\tiny $\pm$ 4} & \textbf{90} {\tiny $\pm$ 9} & \textbf{98} {\tiny $\pm$ 2} & \textbf{99} {\tiny $\pm$ 1}\\
    \cmidrule{2-8}
    & \texttt{medium-stitch-v0} & \textbf{99} {\tiny $\pm$ 2} & \textbf{99} {\tiny $\pm$ 1} & \textbf{98} {\tiny $\pm$ 0} & \textbf{97} {\tiny $\pm$ 3} & \textbf{99} {\tiny $\pm$ 1} & \textbf{98} {\tiny $\pm$ 2}\\
    & \texttt{large-stitch-v0} & 81 {\tiny $\pm$ 10} & \textbf{87} {\tiny $\pm$ 11} & \textbf{93} {\tiny $\pm$ 6} & 41 {\tiny $\pm$ 9} & \textbf{94} {\tiny $\pm$ 4} & 84 {\tiny $\pm$ 5}\\
    \cmidrule{1-8}
    
    \multirow[c]{4.5}{*}{\texttt{antmaze}}
    & \texttt{medium-navigate-v0} & 68 {\tiny $\pm$ 7} & \textbf{88} {\tiny $\pm$ 4} & \textbf{94} {\tiny $\pm$ 3} & 84 {\tiny $\pm$ 5} & \textbf{88} {\tiny $\pm$ 6} & \textbf{94} {\tiny $\pm$ 7}\\
    & \texttt{large-navigate-v0} & 46 {\tiny $\pm$ 2} & 64 {\tiny $\pm$ 4} & \textbf{81} {\tiny $\pm$ 3} & 70 {\tiny $\pm$ 5} & \textbf{77} {\tiny $\pm$ 6} & \textbf{82} {\tiny $\pm$ 5}\\
    \cmidrule{2-8}
    & \texttt{medium-stitch-v0} & 63 {\tiny $\pm$ 8} & 76 {\tiny $\pm$ 8} & 80 {\tiny $\pm$ 5} & 73 {\tiny $\pm$ 4} & 79 {\tiny $\pm$ 8} & \textbf{88} {\tiny $\pm$ 7}\\
    & \texttt{large-stitch-v0} & 41 {\tiny $\pm$ 6} & 63 {\tiny $\pm$ 10} & \textbf{86} {\tiny $\pm$ 6} & 80 {\tiny $\pm$ 5} & 83 {\tiny $\pm$ 3} & \textbf{91} {\tiny $\pm$ 2}\\
    \cmidrule{1-8}

    \multirow[c]{4.5}{*}{\texttt{humanoidmaze}}
    & \texttt{medium-navigate-v0} & 51 {\tiny $\pm$ 2} & 68 {\tiny $\pm$ 5} & 89 {\tiny $\pm$ 7} & \textbf{97} {\tiny $\pm$ 2} & \textbf{92} {\tiny $\pm$ 5} & \textbf{97} {\tiny $\pm$ 2}\\
    & \texttt{large-navigate-v0} & 60 {\tiny $\pm$ 10} & 68 {\tiny $\pm$ 9} & \textbf{82} {\tiny $\pm$ 6} & \textbf{84} {\tiny $\pm$ 5} & \textbf{80} {\tiny $\pm$ 7} & \textbf{85} {\tiny $\pm$ 3}\\
    \cmidrule{2-8}
    & \texttt{medium-stitch-v0} & 51 {\tiny $\pm$ 5} & 83 {\tiny $\pm$ 6} & \textbf{96} {\tiny $\pm$ 3} & 78 {\tiny $\pm$ 4} & \textbf{97} {\tiny $\pm$ 2} & \textbf{97} {\tiny $\pm$ 2}\\
    & \texttt{large-stitch-v0} & 32 {\tiny $\pm$ 7} & 39 {\tiny $\pm$ 6} & \textbf{51} {\tiny $\pm$ 7} & 25 {\tiny $\pm$ 4} & \textbf{54} {\tiny $\pm$ 2} & 50 {\tiny $\pm$ 3}\\
    \cmidrule{1-8}

    {\texttt{antsoccer}}
    & \texttt{medium-navigate-v0} & 20 {\tiny $\pm$ 4} & \textbf{36} {\tiny $\pm$ 3} & \textbf{36} {\tiny $\pm$ 5} & \textbf{31} {\tiny $\pm$ 4} & \textbf{34} {\tiny $\pm$ 3} & \textbf{34} {\tiny $\pm$ 4}\\
    \cmidrule{1-8}
    
    \multirow[c]{4}{*}{\texttt{manipulation}}
    & \texttt{cube-double-play-v0} & \textbf{80} {\tiny $\pm$ 8} & 76 {\tiny $\pm$ 4} & 75 {\tiny $\pm$ 3} & 58 {\tiny $\pm$ 5} & \textbf{84} {\tiny $\pm$ 1} & 73 {\tiny $\pm$ 6}\\
    & \texttt{cube-triple-noisy-v0} & \textbf{56} {\tiny $\pm$ 6} & \textbf{53} {\tiny $\pm$ 4} & \textbf{54} {\tiny $\pm$ 5} & \textbf{54} {\tiny $\pm$ 4} & \textbf{56} {\tiny $\pm$ 6} & \textbf{56} {\tiny $\pm$ 4}\\
    & \texttt{scene-play-v0} & 64 {\tiny $\pm$ 3} & 65 {\tiny $\pm$ 3} & 66 {\tiny $\pm$ 5} & 66 {\tiny $\pm$ 5} & \textbf{73} {\tiny $\pm$ 2} & 66 {\tiny $\pm$ 5}\\
    & \texttt{scene-play-v0-task5} & 1 {\tiny $\pm$ 2} & \textbf{7} {\tiny $\pm$ 8} & 6 {\tiny $\pm$ 4} & \textbf{11} {\tiny $\pm$ 7} & 3 {\tiny $\pm$ 3} & \textbf{15} {\tiny $\pm$ 8}\\

  \bottomrule
  \end{tabular}
}
\end{table}

\newpage
\subsection{Latent Action Space Analysis}
\label{exp:analysis}

We qualitatively study whether the learned latent actions encode a compressed temporally-abstract action that is reusable and has similar effects across the state space (as we intended) or rather encode absolute states, i.e., $s_{t+K}$. We analyze the structure of the latent action space through visualization and statistics of the effects of latent actions. We focus on \texttt{pointmaze-large-navigate} and \texttt{cube-single-noisy} which have lower-dimensional state-action spaces compared to other tasks in our suite, making results simpler to visualize.

\begin{figure}[!b]
\begin{center}
\centerline{\includegraphics[width=0.95\textwidth]{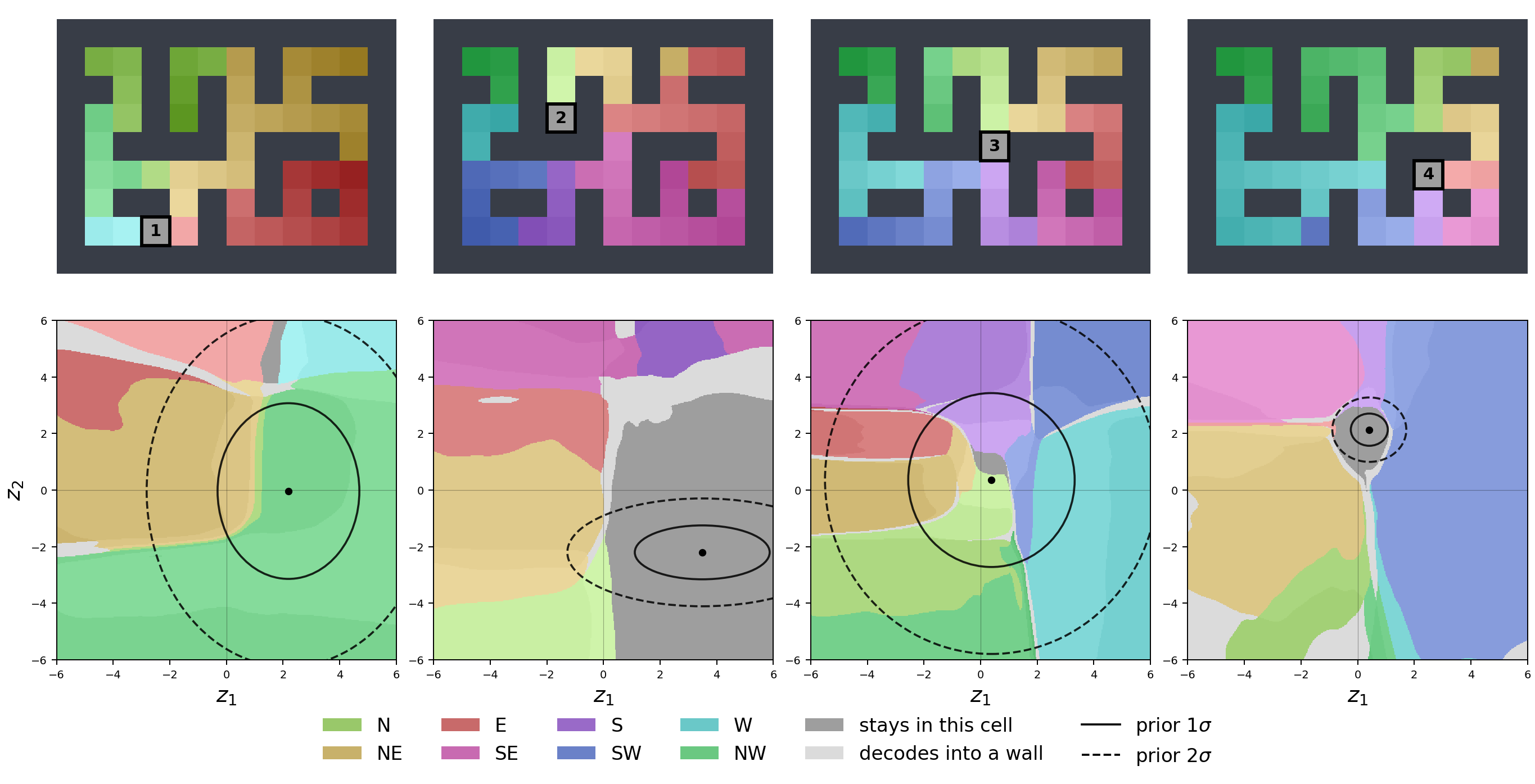}}
\vspace{-2em}
\end{center}
\caption{\textbf{The Temporally-extended Latent Action Space}; \texttt{pointmaze-large-navigate}. \textit{Top}: maze cells colored by their cardinal position relative to the probed state (center of gray numbered cell). Color corresponds to cardinal direction and brightness to geodesic distance. \textit{Bottom}: colors from the above maze mapped to latent actions $z=(z_1,z_2)$ based on where they lead to when input to the Te-LAWM at the probed state. See Sec.~\ref{exp:analysis} for analysis.}
\label{fig:maze_analysis}
\vspace{-1em}
\end{figure}

\textbf{Pointmaze}: Fig.~\ref{fig:maze_analysis} portrays the latent action space and its effects on $4$ representative probe states in \texttt{pointmaze}. Each maze cell in the top row is color-coded by its position relative to the probed state, where colors correspond to cardinal directions and their brightness to geodesic distances (i.e., shortest distance in the maze). Both the state and latent action spaces are $2$-dimensional in this setup, which enables a direct mapping between them. The second row maps latent actions to the colors of the states they lead to when input to the Te-LAWM at the probed state, i.e., $Color\{D_{\theta}\left(s=s_{probe}, z=(z_1, z_2)\right)\}$. Colors in each column represent cardinal directions \textit{relative} to the probed state in each plot and appear in similar regions \textit{across} plots, indicating some level of consistency across the state space, subject to environment dynamics and dataset support. We additionally visualize the learned policy prior, a $2$-dimensional Gaussian, on the latent action space. The prior differs significantly between probed states, capturing the per-state $K$-step-future-state distribution in the dataset. Probe $3$ is positioned in a central intersection of the maze and indeed its prior captures latent actions that lead to all directions while probe $2$ is positioned in a ``dead-end'' and captures a much narrower distribution.

\begin{figure}[ht!]
\begin{center}
\centerline{\includegraphics[width=0.9\textwidth]{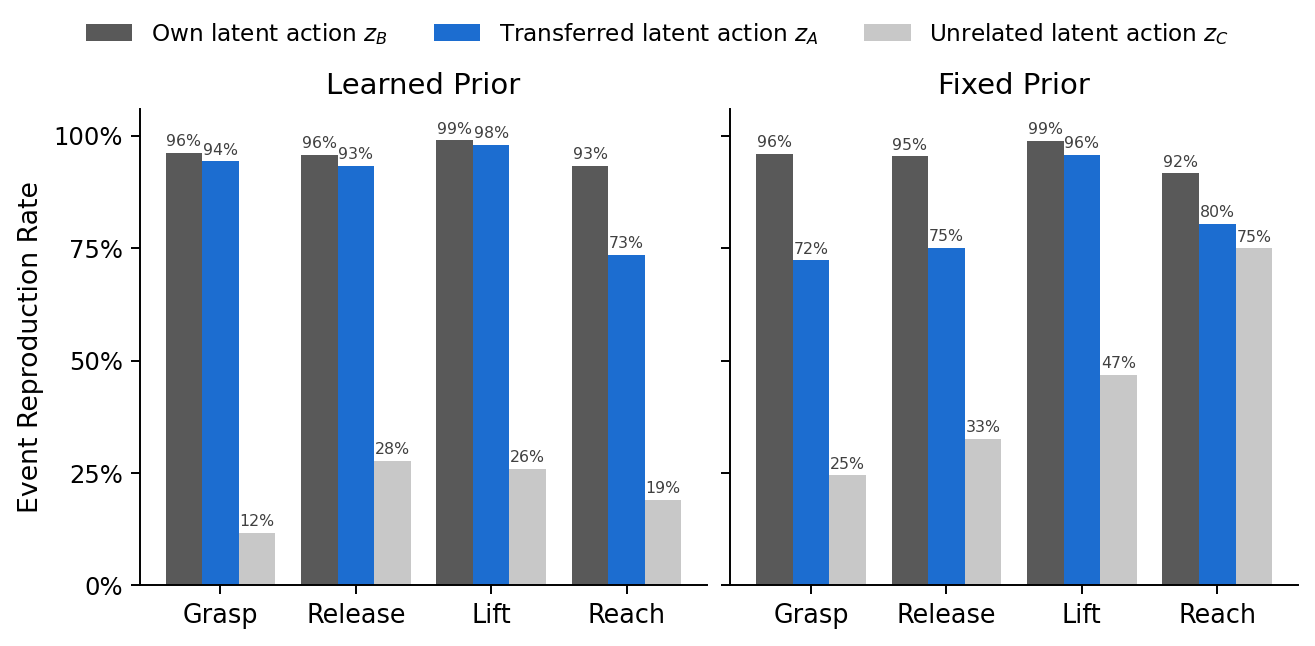}}
\vspace{-1.5em}
\end{center}
\caption{\textbf{Temporally-extended Latent Action Transfer}, \texttt{cube-single-noisy}. State $s^B_t$ is decoded with three latent actions: $B$'s own $z_B$, $z_A$ transferred from another transition carrying the same event label, and an unrelated $z_C$. Bars give the event reproduction rate---the fraction of the outcomes that result in the same event. Results are measured over $30{,}000$ triplets.}
\label{fig:cube_analysis_stats}
\end{figure}

\textbf{Cube}: We sample $300{,}000$ temporally-extended transitions $(s_t, s_{t+K})$ from the dataset, $K$ corresponding to the value Te-LAWM was trained with, and label each by events we define: Grasp, Release, Lift, Reach or Other (see App.~\ref{apdx:res:analysis} for details). For each event (except Other) we draw $30{,}000$ triplets of state transitions $\{A=(s^A_t, s^A_{t+K}), B=(s^B_t, s^B_{t+K}), C=(s^C_t, s^C_{t+K})\}$ where $A$ and $B$ carry the same label while $C$ carries a different one. Every transition is encoded with the LAM's inverse dynamics model, $z_X = I_{\theta}(s^X_t, s^X_{t+K})$. We then measure whether applying $z_A$ at $s^B_t$, i.e., decoding it with the Te-LAWM $D_\theta$, results in the same event. $B$ is chosen to have the same label as $A$ to ensure the event is affordable in state $B$ (e.g., the cube is close enough to be grasped), and $C$ has a different label as a control that verifies that not all latent actions result in the same event at a given state $B$. $z_A$ transfers to $s^B_t$ near $100\%$ of cases for Grasp, Release and Lift and $73\%$ of cases for Reach, while $z_C$ results in the same effect less than $28\%$ of cases. The fixed prior variant exhibits much poorer transfer. See Fig.~\ref{fig:cube_analysis_stats} for statistics and App. Fig.~\ref{fig:cube_analysis_showcase} for rendered examples.

\section{Conclusion}
\label{conclusion}

We study using world models for high-level planning to overcome the curse of horizon limiting their look-ahead and stitching capabilities. We propose a simple design which jointly learns a temporal action abstraction, forward dynamics, and a prior policy under a single objective. We demonstrate its utility for generating subgoals in a hierarchical offline GCRL framework.
Our empirical study highlights the limitations of low-level planning in reasoning over long horizons as well as model-free subgoal generation in goal stitching. Our framework performs well in diverse settings and particularly excels in long-horizon tasks that require composing experience from different dataset trajectories. Ablations show that temporal action abstraction via dynamics prediction and autoregressive subgoal generation are properties essential to enabling these capabilities. Our latent action space analysis found that the learned prior has a key role in shaping the latent actions to be more interpretable and transferable across the state space.

Our study isolates method capabilities from challenges in visual representation learning. We present results on visual navigation in App.~\ref{apdx:res:visual} using a simple pretrained latent representation as input to the Te-LAWM. Further exploring pretrained compact representations of images or learning them concurrently with latent actions within our framework is left for future work.
Te-LAWM inherits the limitations of LAMs, including the inability to distinguish state dynamics induced by the agent due to its unsupervised nature~\citep{zhang2026latent}. Future work can study integrating factored structure~\citep{daniel2026latent, wang2026factored} to the temporally-extended latent actions to create disentanglement that can benefit downstream supervision.
Finally, using the same low-level value function for all methods allowed us to isolate and reveal the capabilities temporally-extended world models enable compared to single-step world models and model-free approaches. Future work can incorporate high-level value functions within our framework, and investigate the use of temporally-extended latent actions in value learning.

\newpage

\subsection*{AI use statement}

In this work, we used generative AI tools solely for coding assistance and to polish writing in some parts of the paper. AI-generated code was verified and tested for correctness by the the authors. We take responsibility for the final content of this work, including text, claims or artifacts produced with the aid of generative AI.

\subsection*{Ethics statement}

Our work advances methods for Goal-conditioned Reinforcement Learning and World Models. The experiments in this paper were conducted in simulated environments, with no involvement of human subjects or privacy concerns, and we do not foresee any ethical or societal risks from this work.

\subsection*{Reproducibility statement}

We are committed to enabling full reproducibility of our work. We have included comprehensive implementation and evaluation details throughout the paper and in the Appendix. \url{https://github.com/DanHrmti/TeLAWM} contains code to reproduce all of the experiments in this work to facilitate future research.

\subsubsection*{Acknowledgments}
We thank Sergio Orozco and Anna Hakhverdyan for helpful discussions in early stages of this work.
This work was supported in part by ONR REPRISM MURI N00014-24-1-2603 and ONR grant 00014-22-1-2592.
This research was conducted using computational resources and services at the Center for Computation and Visualization, Brown University.

\bibliography{iclr2027_conference}
\bibliographystyle{iclr2027_conference}

\newpage
\appendix

\section*{Appendix}

\section{Extended Related Work}
\label{apdx:related}

\textbf{Hierarchical Offline Goal-conditioned Reinforcement Learning}. Various recent hierarchical RL methods exploit subgoal structure in offline data to tackle challenges in long-horizon decision-making. \citet{park2023hiql} propose a simple policy hierarchy extracted from a single value function which aims to sidestep compounding value approximation error. Other approaches tackle it directly by learning high-level value functions~\citep{ahn2026option, park2026horizon}. Some approaches leverage additional structure by incorporating local dynamics regularity~\citep{dayal2026exploiting, wibault2026abstraction, kilic2026effectdriven}, entity factorization~\citep{haramati2026hierarchical}, physics priors~\citep{giammarino2026physics, giammarino2026goal} and graph construction~\citep{baek2025graphassisted, opryshko2026testtime, shehmar2026laplacian}. Compared to the above methods, which are either model-free, construct a graph-based model for planning or do not plan, we employ a model-based high-level subgoal generator in the form of planning with a latent action world model.

\textbf{Temporal Action Abstraction for Sequential Decision-making} has been explored in various forms, including options~\citep{sutton1999between, konidaris2018skills, Bagaria2020Option, wibault2026q}, skills as encoded action sequences~\citep{pertsch2021accelerating, shi2022skillbased, kilic2026effectdriven}, encoded trajectories~\citep{ajay2021opal, zhangefficient, li2024efficient, kobayashi2025emergent} and latent representations of state transitions~\citep{mandlekar2020iris, li2022hierarchical, chitnis2024iql}. Our form of action abstraction is most closely related to the latter category.

\textbf{Latent Action Models} infer action-like representations from observations alone, an idea introduced to learn latent-action policies from action-free data \citep{edwards2019imitating, schmidt2024learning} and later scaled to world models trained on internet and in-the-wild videos~\citep{bruce2024genie, gao2025adaworld, garrido2026learning}. The ability to leverage unlabeled video has made latent actions especially attractive in robotics, where action-labeled data is scarce. Latent actions have been used to pretrain robotic policies and world models on large-scale action-free video data~\citep{ye2025latent, jang2025dreamgen, gao2026dreamdojo}. Because they abstract away embodiment-specific controls, they can also serve as a shared action space for cross-embodiment transfer~\citep{bu2025univla, huang2026crossembodiment}. Recently, variants that incorporate factored~\citep{daniel2026latent, wang2026factored, nam2026latent} and hierarchical~\citep{kim2026hierarchical} structure in latent action learning pipelines have been proposed. Compared to the above LAMs that model single-step transitions, we propose learning a \emph{temporally-extended} LAM.

\section{Method Implementation Details}
\label{apdx:impl}
In this section we provide comprehensive implementation details for our method, baselines and ablations in our experiments. For code implementations see our official repository: \url{https://github.com/DanHrmti/TeLAWM}. Tables~\ref{tab:method_comparison} and~\ref{tab:alg_comparison} compare methods with respect to various algorithmic aspects. We implement all methods in PyTorch based on official implementations and LeanRL: \url{https://github.com/meta-pytorch/LeanRL}, a more efficient version of CleanRL~\citep{huang2022cleanrl}. All methods utilize the value functions of a goal-conditioned variant of IQL~\citep{kostrikov2022offline}. Low-level policies are extracted for all methods (except SAW) from IQL Q-functions with DDPG+BC~\citep{fujimoto2021minimalist}. All agent components are $5$-layer MLPs with a hidden dimension of $512$, GeLU activation~\citep{hendrycks2016gaussian} and layer normalization \citep{ba2016layer} (except for the output layer). All subgoal-generating methods follow the same planning procedure: (i) when the goal-conditioned value is within a goal vicinity threshold $\tau_\text{gv}$, we terminate planning and condition the low-level policy on the goal until the end of the episode and (ii) when the subgoal-conditioned value is within a subgoal reaching thresold $\tau_\text{sg}$, the method replans. We report shared hyperparameters in Table~\ref{tab:hp-rl-shared}.

\begin{table}[ht]
\centering
\caption{\textbf{Shared Hyperparameters}.}
\label{tab:hp-rl-shared}
\scalebox{0.75}{
\begin{tabular}{lcccccc}
\toprule
Hyperparameter & Value \\
\midrule
Batch size & $1024$ \\
Learning rate & $0.0003$ \\
Optimizer & Adam~\citep{kingma2017adammethodstochasticoptimization} \\
Gradient steps & 1000000 \\
Gradient clip norm & $20$ \\
Discount factor $\gamma$ & $0.999$ (\texttt{large,humanoidmaze}), $0.99$ (other) \\
Target smoothing coefficient $\tau$ & $0.005$ \\
IQL expectile & $0.9$ (manipulation, \texttt{antsoccer}), $0.7$ (locomotion) \\
BC weighting term (DDPG+BC) $\alpha$ & $0.01$ (\texttt{pointmaze}), $0.4$ (\texttt{humanoidmaze}), $0.2$ (\texttt{antsoccer-arena}), \\
 & $0.5$ (\texttt{antsoccer-medium-navigate}), $3.0$ (\texttt{play}), 0.1 (others) \\
\{SAW, HIQL\} AWR temperature $\beta$ & $3.0$ \\
Goal vicinity threshold $\tau_\text{gv}$ & 100 (\texttt{humanoidmaze}), 10 (\texttt{cube-single}), 70 (\texttt{antsoccer-arena}), \\
 & $50$ (\texttt{antsoccer-medium-navigate}), 30 (others) \\
Subgoal reaching threshold & 3 (\texttt{pointmaze}), 0 (\texttt{cube}), 1 (\texttt{scene}), 10 (others) \\
Policy Goal Sampling ($p_\text{cur}^\mathcal{D}, p_\text{traj}^\mathcal{D}, p_\text{geom}^\mathcal{D}, p_\text{rand}^\mathcal{D}$) & ($0, 0.5, 0, 0.5$) (\texttt{stitch}), ($0, 1, 0, 0$) (others) \\
Value Goal Sampling ($p_\text{cur}^\mathcal{D}, p_\text{traj}^\mathcal{D}, p_\text{geom}^\mathcal{D}, p_\text{rand}^\mathcal{D}$) & ($0.2, 0, 0.5, 0.3$) \\
\bottomrule
\end{tabular}
}

\end{table}

\textbf{Te-LAWM (ours)}: Temporally-extended Latent Action World Model. As detailed in Sec. \ref{method:telam}, Te-LAWM learns a temporally-extended latent action space by jointly training a multi-step latent action model (LAM), consisting of multi-step inverse and forward dynamics models. We also learn a state-conditioned prior to generate these temporally-extended latent actions, which the forward dynamics model can map to corresponding multi-step future states. At test-time, Te-LAWM performs autoregressive planning up to a desired depth $d$. Temporally-extended latent actions sampled from the prior generate a set of initial future states $S_1$. This process is repeated, conditioning the prior on the newly generated states to produce subsequent states up to $S_d$. We evaluate the imagined trajectories using a pretrained goal-conditioned IQL value function $V$ which scores the final state set $V(S_d, g)$, and select the trajectory with the highest value. Depending on the environment, we set the subgoal either to the first or last state in that trajectory ($\tilde d$ in Table~\ref{tab:te-lawm-hp}). Finally, employing receding horizon control for $n$ steps, a pretrained IQL policy is conditioned on this selected subgoal to execute the corresponding low-level control actions. The per-environment hyperparameters are presented in Table \ref{tab:te-lawm-hp} and the full planning procedure in Alg.~\ref{alg}.

\begin{table}[ht]
\centering
\caption{\textbf{Te-LAWM Hyperparameters.}}
\label{tab:te-lawm-hp}

\scalebox{0.7}{
\begin{tabular}{llccccccc}
\toprule
\multicolumn{2}{c}{Environment} & LAM latent dim. & KL $\beta$ & $K$ & $n$ & $d$ & $\tilde d$ & $N$ \\
\midrule

\multirow{4.5}{*}{\texttt{pointmaze}}
& \texttt{pointmaze-medium-navigate-v0} & 2 & 0.004 & 25 & 10 & 2 & 1 & 128 \\
& \texttt{pointmaze-large-navigate-v0} & 2 & 0.004 & 100 & 10 & 2 & 1 & 128 \\
\cmidrule{2-9}
& \texttt{pointmaze-medium-stitch-v0} & 2 & 0.004 & 25 & 10 & 2 & 1 & 128 \\
& \texttt{pointmaze-large-stitch-v0} & 2 & 0.004 & 100 & 10 & 2 & 1 & 128 \\
\cmidrule{1-9}

\multirow{4.5}{*}{\texttt{antmaze}}
& \texttt{antmaze-medium-navigate-v0} & 8 & 0.004 & 25 & 10 & 2 & 1 & 128 \\
& \texttt{antmaze-large-navigate-v0} & 8 & 0.004 & 50 & 10 & 2 & 1 & 128 \\
\cmidrule{2-9}
& \texttt{antmaze-medium-stitch-v0} & 8 & 0.004 & 25 & 10 & 2 & 1 & 128 \\
& \texttt{antmaze-large-stitch-v0} & 8 & 0.004 & 50 & 10 & 2 & 1 & 128 \\
\cmidrule{1-9}

\multirow{4.5}{*}{\texttt{humanoidmaze}}
& \texttt{humanoidmaze-medium-navigate-v0} & 21 & 0.04 & 100 & 10 & 2 & 2 & 128 \\
& \texttt{humanoidmaze-large-navigate-v0} & 21 & 0.04 & 100 & 10 & 2 & 2 & 128 \\
\cmidrule{2-9}
& \texttt{humanoidmaze-medium-stitch-v0} & 21 & 0.04 & 100 & 10 & 2 & 2 & 128 \\
& \texttt{humanoidmaze-large-stitch-v0} & 21 & 0.04 & 100 & 10 & 2 & 2 & 128 \\
\cmidrule{1-9}

\multirow{3}{*}{\texttt{antsoccer}}
& \texttt{antsoccer-arena-navigate-v0} & 8 & 0.004 & 50 & 10 & 2 & 2 & 128 \\
& \texttt{antsoccer-arena-stitch-v0} & 8 & 0.004 & 50 & 10 & 2 & 2 & 128 \\
& \texttt{antsoccer-medium-navigate-v0} & 8 & 0.004 & 100 & 10 & 2 & 1 & 128 \\
\cmidrule{1-9}

\multirow{6.5}{*}{\texttt{cube}}
& \texttt{cube-single-play-v0} & 5 & 0.004 & 10 & 10 & 2 & 2 & 1024 \\
& \texttt{cube-double-play-v0} & 5 & 0.004 & 50 & 50 & 2 & 2 & 1024 \\
& \texttt{cube-triple-play-v0} & 5 & 0.004 & 50 & 50 & 2 & 2 & 1024 \\
\cmidrule{2-9}
& \texttt{cube-single-noisy-v0} & 5 & 0.004 & 10 & 10 & 8 & 8 & 1024 \\
& \texttt{cube-double-noisy-v0} & 5 & 0.004 & 10 & 10 & 8 & 8 & 1024 \\
& \texttt{cube-triple-noisy-v0} & 5 & 0.004 & 10 & 10 & 8 & 8 & 1024 \\
\cmidrule{1-9}

\multirow{2.5}{*}{\texttt{scene}}
& \texttt{scene-play-v0} & 5 & 0.004 & 50 & 50 & 2 & 2 & 128 \\
\cmidrule{2-9}
& \texttt{scene-noisy-v0} & 5 & 0.004 & 50 & 10 & 2 & 2 & 128 \\

\bottomrule
\end{tabular}
}

\end{table}

\textbf{Fixed Prior Te-LAWM}: a Te-LAWM ablation which removes the learned prior. Temporally-extended latent actions are sampled from the standard normal distribution $\mathcal{N}(0, I)$. All other aspects of the model are identical to Te-LAWM.

\textbf{Single-step Te-LAWM}: a Te-LAWM ablation which restricts the planning depth to $d{=}1$. All other aspects of the model are identical to Te-LAWM except for the subgoal distance $K$, which is set to $K \times d$ of the original Te-LAWM on most tasks  (see Table~\ref{tab:single_step_k}).

\begin{table}[t]
\centering
\caption{\textbf{Single-step Te-LAWM subgoal distance $K$.}}
\label{tab:single_step_k}
\scalebox{0.6}{
\begin{tabular}{cl}
\toprule
$K$ & Environments \\
\midrule
50 &
\texttt{pointmaze-medium},
\texttt{antmaze-medium},
\texttt{cube-triple-noisy-v0} \\

100 &
\texttt{pointmaze-large-stitch-v0},
\texttt{antmaze-large},
\texttt{antsoccer-medium-navigate-v0},
\texttt{cube-double-play-v0},
\texttt{scene-play-v0} \\

200 &
\texttt{pointmaze-large-navigate-v0},
\texttt{humanoidmaze} \\
\bottomrule
\end{tabular}
}

\end{table}

\textbf{Action-cond}: a Te-LAWM ablation which replaces the $s_{t+K}$ input to the encoder with the action chunk. The rest of the model components are unchanged. Particularly, the decoder output target remains prediction of $s_{t+K}$.

\textbf{ACWM}: Action Chunk World Model. To ablate Te-LAWM's temporal action abstraction, we train a multi-step forward dynamics model, $D_\theta(s_t, a_{t:t+K-1}) \rightarrow \hat{s}_{t+K}$, that conditions directly on raw action chunks rather than latent representations thereof. Alongside this, we train a diffusion policy via imitation learning \citep{chi2023diffusionpolicy} to predict these action chunks. At test-time, candidate action chunks are sampled from the diffusion policy with sampling temperature $1.0$, while the subsequent planning, scoring, and execution procedures remain identical to Te-LAWM. The diffusion policy is trained with $20$ denoising steps and a cosine noise schedule \citep{nichol2021improved}.

\begin{figure}[t]
    \centering
    \includegraphics[width=0.8\linewidth]{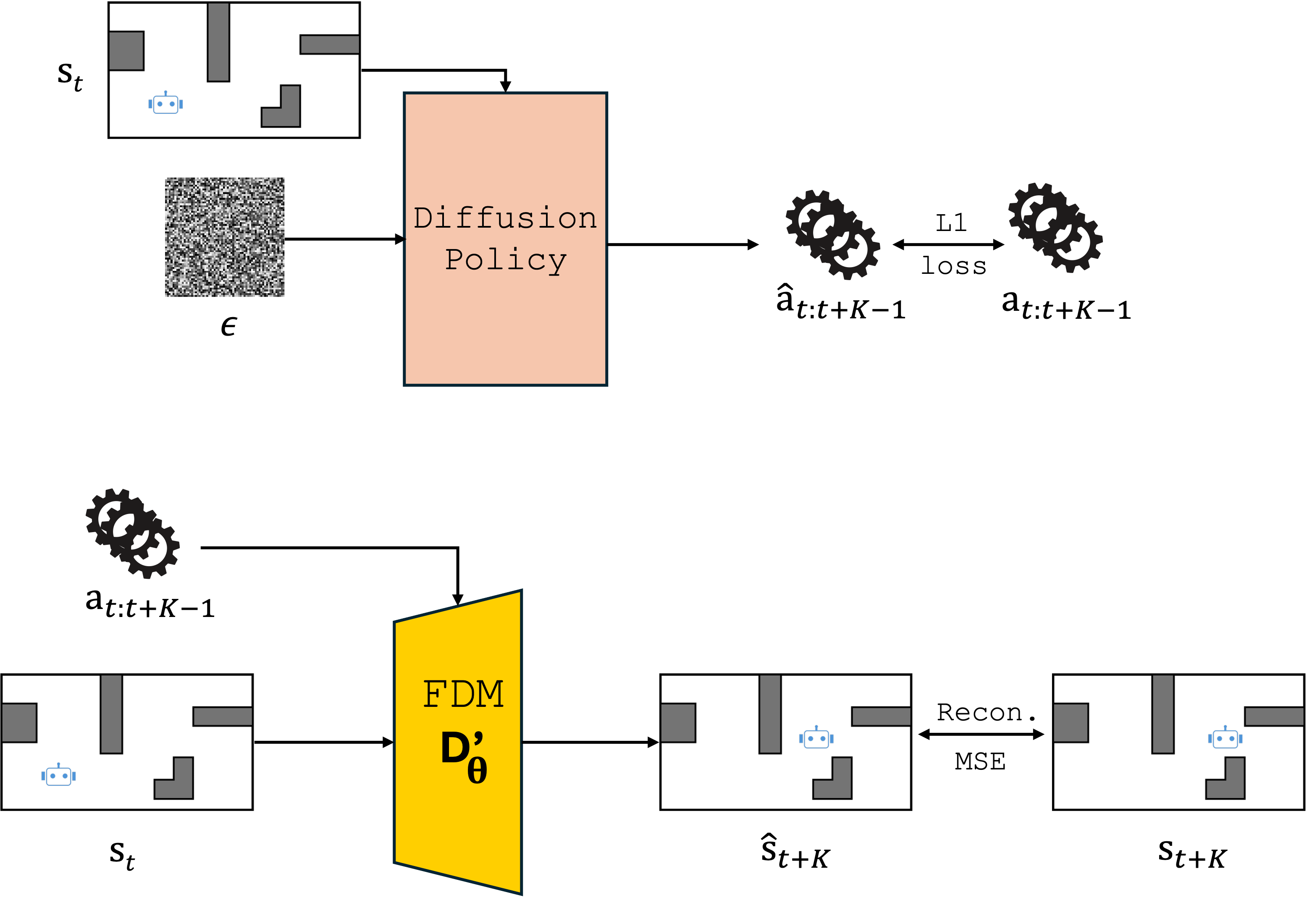}
    \caption{\textbf{Action Chunk World Model (ACWM).} The forward dynamics model conditions directly on raw action chunks $a_{t:t+K-1}$ to predict future states $\hat{s}_{t+K}$. An action-chunk diffusion policy trained via imitation learning serves as a prior for sampling candidate action chunks for subgoal planning.}
    \label{fig:acwm}
\end{figure}
 
\textbf{LACWM}: Latent Action Chunk World Model. To ablate the Te-LAWM temporal action abstraction learning procedure, we derive our latent action space directly from raw action chunks rather than action-free data. Specifically, we employ a state-conditioned VAE \citep{sohn2015learning} to encode these action chunks into latent representations. A state-conditioned prior is jointly learned alongside the CVAE, followed by training a multi-step forward dynamics model, $D_\theta$, which conditions on these learned latents. At test-time, candidate latent representations are sampled from the learned prior, while all subsequent planning, scoring, and execution procedures remain identical to Te-LAWM.

\begin{figure}[t]
    \centering
    \includegraphics[width=0.8\linewidth]{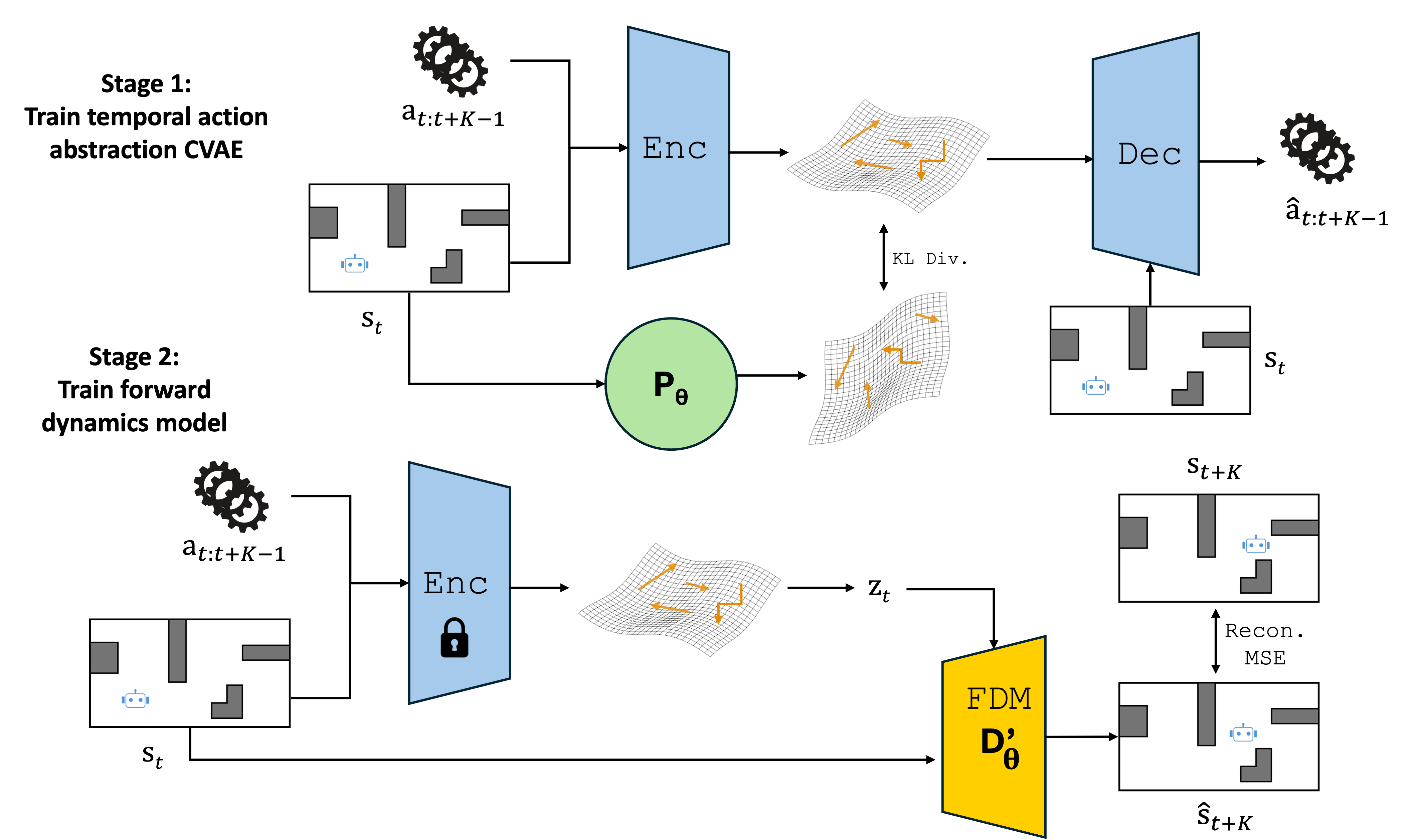}
    \caption{\textbf{Latent Action Chunk World Model (LACWM).} LACWM jointly learns a state-conditioned VAE a $P'_\theta$ to encode raw action chunks. A forward dynamics model $D'_\theta$ is trained to predict multi-step-next-states given frozen VAE latent representations of action chunks. Once trained, $P'_\theta$ and $D'_\theta$ are used for planning in the same way as the Te-LAWM.}
    \label{fig:lacwm}
\end{figure}

\begin{table}[t]
\centering
\caption{\textbf{Comparison of Te-LAWM variants and ablations.}}
\label{tab:alg_comparison}
\scalebox{0.8}{
\begin{tabular}{lcccccc}
\toprule
Attribute & ACWM & LACWM & Action-cond & Fixed Prior & Single-step & Te-LAWM \\
\midrule
\textit{Action abstraction} &
\xmark &
\cmark &
\cmark &
\cmark &
\cmark &
\cmark \\

\textit{Abstraction via dynamics prediction} &
\xmark &
\xmark &
\cmark &
\cmark &
\cmark &
\cmark \\

\textit{Learned from action-free data} &
\xmark &
\xmark &
\xmark &
\cmark &
\cmark &
\cmark \\

\textit{State-conditioned prior} &
\cmark &
\cmark &
\cmark &
\xmark &
\cmark &
\cmark \\

\textit{Autoregressive subgoal prediction} &
\cmark &
\cmark &
\cmark &
\cmark &
\xmark &
\cmark \\

\bottomrule
\end{tabular}
}
\end{table}

\textbf{IQL}: Implicit Q-Learning. This baseline corresponds to a goal-conditioned agent based on IQL~\citep{kostrikov2022offline}. We extract a policy from the learned $Q$-value function using Deep Deterministic Policy Gradient with a Behavior Cloning penalty term (DDPG+BC) \citep{fujimoto2021minimalist}.We base our implementation on the official OGBench implementation at \url{https://github.com/seohongpark/ogbench}. For \texttt{humanoidmaze-large} environments we additionally employ $5$-step returns in value learning.

\textbf{TD-MPC}: Temporal-Difference Model Predictive Control. This baseline corresponds to the offline RL variant of TD-MPC \citep{Hansen2022tdmpc, hansen2024tdmpc2}, called IQL-TD-MPC, introduced in \citet{chitnis2024iql}. A world model is trained offline to predict the one-step future state $s_{t+1}$ given state $s_t$ and action $a_t$ using reconstruction loss. It is implemented as a $4$-layer MLP with a hidden dimension of $512$. We reuse the trained IQL's value functions and policy. At test-time, actions are dynamically selected using the Model Predictive Path Integral (MPPI) \citep{williams2015model} algorithm to optimize $512$ candidate action sequences over a fixed-length planning horizon. The optimization process runs for $6$ iterations and in each iteration, the top $64$ scoring trajectories are used to update the sampling distribution for the next pass. The world model simulates these trajectories to the end of the horizon, where the value function scores the resulting final states, guiding the policy to execute the first $3$ steps of the highest-yielding sequence before replanning. We base our implementation on the official TD-MPC2 \citep{hansen2024tdmpc2} implementation at \url{https://github.com/seohongpark/ogbench}. \url{https://github.com/nicklashansen/tdmpc2}.

\textbf{SAW}: Subgoal Advantage-Weighted Policy Bootstrapping. Based on the method proposed in \citet{zhou2026flattening}. SAW trains two policies --- a waypoint policy and a low-level goal-reaching policy --- and regularizes the low-level policy to match the waypoint policy whenever subgoals yield a high advantage. Through this policy bootstrapping, the low-level policy absorbs the high-level reasoning, allowing it to act entirely on its own at inference time without needing to query the explicit hierarchical structure. We reuse the trained IQL's value functions and extract both policies using AWR and hence do not employ goal representation. We note that the low-level policy is extracted using a $Q+V$ version of AWR for parity with the low-level policies of all the other methods we experiment with in this work. We tune two key hyperparameters across environments. For the scaling factor $\beta$ of KL-divergence loss between the low-level policy and the waypoint policy, we use $0.3$ for \texttt{cube-single}, $1.0$ for \texttt{cube-\{double, triple\}} and $3.0$ for the other environments. For the subgoal distance $K$, we use $100$ for the \texttt{humanoidmaze} environments, $10$ for the manipulation environments, and $25$ for the rest. We base our implementation on the author-provided implementation at \url{https://github.com/johnlyzhou/saw}.

\textbf{HIQL}: Hierarchical Implicit Q-Learning. This baseline corresponds to an agent based on HIQL~\citep{park2023hiql}. We adapt the official implementation to make it similar to the other methods for a fair comparison while keeping the core attributes unchanged. Specifically, we reuse the trained IQL's value functions and employ its policy as HIQL's low-level policy. Hence, the low-level policy is trained on the goal distribution rather than the subgoal distribution and goal representation networks are dropped. The high-level policy is trained with AWR using the IQL value function. For the subgoal distance $K$, we use $100$ for the \texttt{humanoidmaze} environments, $10$ for the manipulation environments, and $25$ for the rest. We base our implementation on the official OGBench implementation at \url{https://github.com/seohongpark/ogbench}.

\textbf{SD}: Subgoal Diffuser. This approach represents Diffusers~\citep{janner2022diffuser, lu2025what} as high-level subgoal planners~\citep{li2023hierarchical, chen2024simple} in offline sequential decision-making. We construct a hierarchical baseline agent similar to Te-LAWM, replacing the latent action model with a goal-conditioned diffusion model~\citep{sohl2015deep, ho2020denoising} for subgoal generation. Subgoal selection and low-level action execution is identical to Te-LAWM.
SD is trained using a cosine noise schedule~\citep{nichol2021improved} over $20$ diffusion steps to reconstruct $s_{t+K}$ given the current state $s_t$ and goal $g$. At test time, candidate subgoals are generated via $10$ DDIM~\citep{song2021denoising} denoising steps. SD inherits all shared environment-specific hyperparameters from Te-LAWM (Table \ref{tab:te-lawm-hp}).

\begin{algorithm}[th!]
\caption{Hierarchical Subgoal Planning with the Te-LAWM}
\label{alg}
\begin{algorithmic}[1]
\Require Initial state $s_t$, goal $g$, Te-LAWM $D_{\theta}$,
latent action policy $P_{\theta}$, low-level policy $\pi_{\phi}$,
value function $V_{\phi}$, number of subgoal candidates $N$,
planning steps $d$, subgoal depth $\tilde d$, subgoal timeout $T_{sg}$,
subgoal threshold $\epsilon_{sg}$, goal threshold $\epsilon_g$
\Ensure Actions $a_t$ executed toward subgoal $\tilde{g}$

\While{$V_{\phi}(s_t,g) < \epsilon_g$}

    \Statex \Comment{Generate $N$ subgoal candidates in parallel}
    \State $\mathcal{S}_0 \gets \{s_t\}_{i=1}^{N}$
    \For{$k=0,\ldots,d-1$}
        \State $\mathbf{z}_k \sim P_{\theta}(\cdot\mid\mathcal{S}_k)$
        \State $\mathcal{S}_{k+1} \gets
        D_{\theta}(\mathcal{S}_k,\mathbf{z}_k)$
    \EndFor
    \State $\{\tilde{s}^i\}_{i=1}^{N} \gets \mathcal{S}_d$

    \Statex \Comment{Select trajectory with the highest final state value}
    \State $i^* \gets
    \argmax_{i}
    V_{\phi}(\tilde{s}^i,g)$

    \Statex \Comment{Extract subgoal from selected trajectory}
    \State $\tilde g \gets
    S_{\tilde d}^{i^*}$

    \Statex \Comment{Execute low-level policy toward subgoal}
    \State $j \gets 0$
    \While{$V_{\phi}(s_t,\tilde{g}) < \epsilon_{sg}$
    \textbf{and} $j<T_{sg}$}
        \State $a_t \gets \pi_{\phi}(s_t,\tilde{g})$
        \State Execute $a_t$ and observe $s_{t+1}$
        \State $t \gets t+1$
        \State $j \gets j+1$
    \EndWhile

\EndWhile

\State Execute $\pi_{\phi}(s_t,g)$ until end of episode

\end{algorithmic}
\end{algorithm}

\section{Additional Results}
\label{apdx:res}

\subsection{Main Results}
\label{apdx:res:main}

Our evaluation protocol tests performance on $20$ episodes per $5$ OGBench predefined initial state and goal pairs which are slightly randomized in each episode.

\begin{figure}[ht!]
\begin{center}
\centerline{\includegraphics[width=0.9\textwidth]{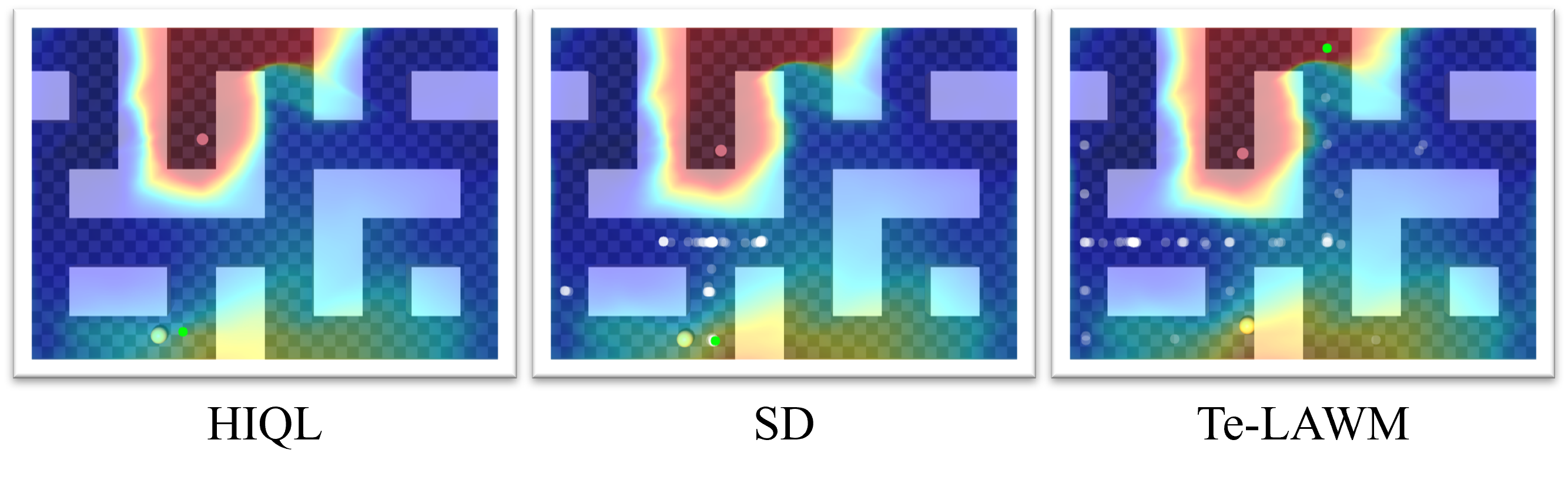}}
\vspace{-2.5em}
\end{center}
\caption{\textbf{Subgoal Generation Comparison}; \texttt{pointmaze-large-stitch-v0}. The images contrast the subgoal candidates produced by each hierarchical method. The heatmap overlaid on the maze represents a learned goal-conditioned value landscape for the goal point in red. HIQL produces a single subgoal. SD and Te-LAWM capture a distribution over subgoals (white points) and select the one with the highest value (green point). SD is limited by the in-trajectory future states present in the \texttt{stitch} dataset while Te-LAWM stitches dataset trajectories to produce more distant subgoals that allow the agent to progress towards the goal.}
\label{fig:subgoal_stitching_v2}
\end{figure}

Fig.~\ref{fig:subgoal_stitching_v2} presents an additional example comparing method's generated subgoals which highlights Te-LAWM's ability to perform subgoal stitching.

\begin{figure}[ht!]
\begin{center}
\centerline{\includegraphics[width=0.8\textwidth]{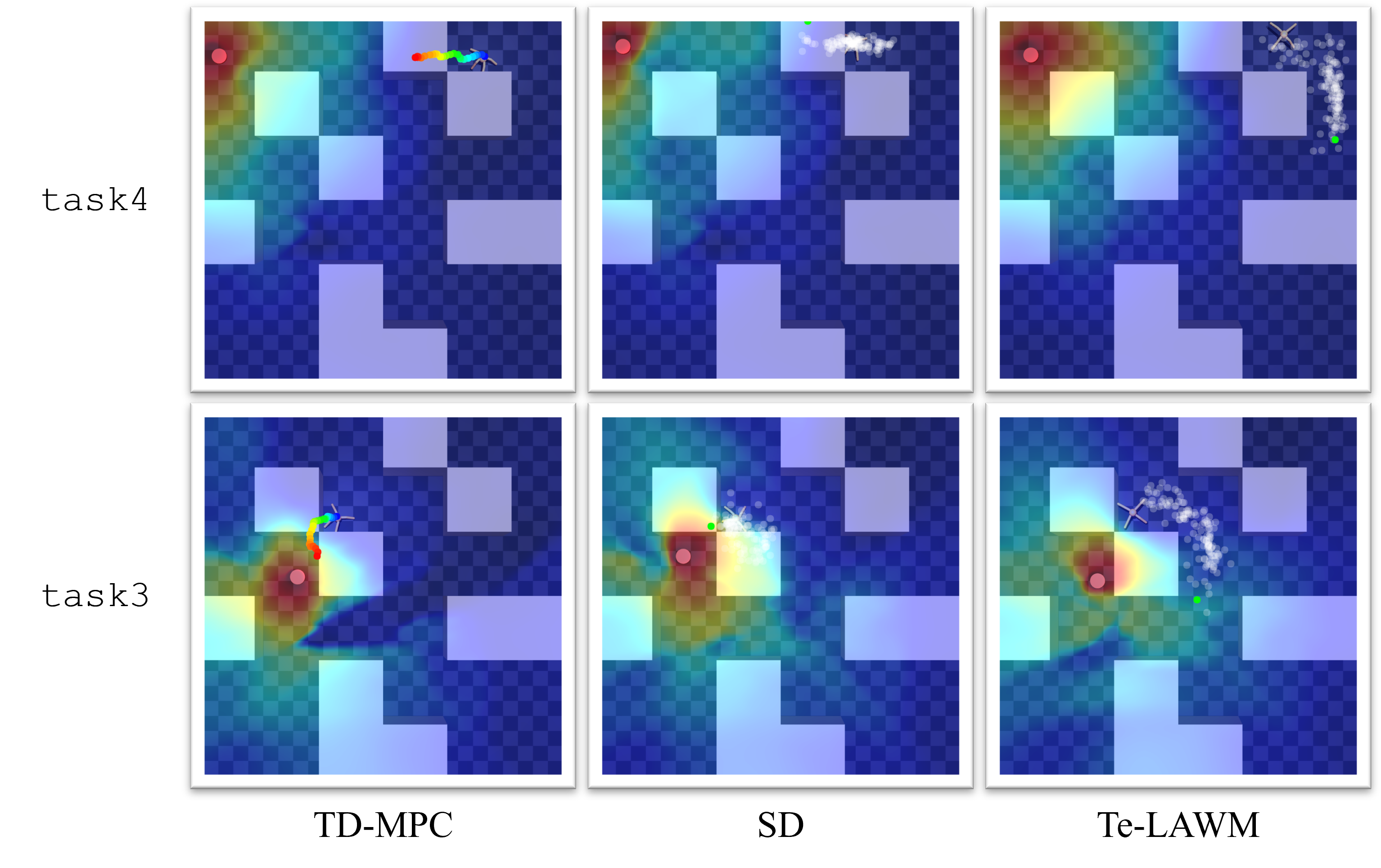}}
\vspace{-2.5em}
\end{center}
\caption{\textbf{Baseline Failure Modes}; \texttt{antmaze-medium-navigate-v0}. The heatmap overlaid on the maze represents a learned goal-conditioned value landscape for the goal point in red. TD-MPC plans with MPPI which can steer from the support of the dataset and this case, select plans that traverse walls. SD---a goal-conditioned subgoal generator---occasionally produces subgoals biased towards the goal that disregard the wall positions. Te-LAWM largely avoids these failure modes since it plans within the dataset distribution using the learned latent action prior and is not goal-conditioned.}
\label{fig:subgoal_failures_antmaze}
\end{figure}

Fig.~\ref{fig:subgoal_failures_antmaze} presents planning failure modes in baselines compared to the Te-LAWM.

\subsection{Visual Navigation}
\label{apdx:res:visual}

We demonstrate that our framework can be applied to high-dimensional observations by training the Te-LAWM on fixed latent representations of images. Results on \texttt{visual-antmaze} tasks compared to baselines are presented in Tab.~\ref{tab:visual}. Te-LAWM outperforms or matches all baselines.

\textbf{Implementation Details}: IQL is trained directly from pixels following the OGBench implementation. All subgoal generation modules operate on a frozen $32$-dimensional latent representation learned with a convolutional autoencoder trained per task on the offline dataset. It is trained for $200K$ steps with batch size $256$ under three losses: (1) pixel MSE reconstruction; (2) a reward head on the latent with weight $1.0$, whose gradients force goal-relevant information into the representation; (3) an $L_2$ penalty on the latent with weight $0.001$. At test-time, subgoals are generated in the latent space and decoded before being evaluated and fed to the IQL policy. All methods use the same per-task hyperparameters as the corresponding state tasks, with the exception that Te-LAWM uses $K=50$ and $d=4$ on \texttt{visual-antmaze-large-navigate}.  

\begin{table}[t!h]
  \caption{
  \textbf{Visual Antmaze Results.}
  Success rates averaged across $3$ seeds. See App.~\ref{apdx:impl} for method implementation details. Best results up to a standard deviation are highlighted in \textbf{bold}.
  }
  \label{tab:visual}
  \centering
  \scalebox{0.80}
  {
  \begin{tabular}{llllll}
  \toprule
  \textbf{Task} & \textbf{IQL} & \textbf{HIQL} & \textbf{SD} & \textbf{Te-LAWM} \\
  \midrule
    \texttt{visual-antmaze-medium-navigate-v0} & \textbf{92} {\tiny $\pm$ 3} & 86 {\tiny $\pm$ 5} & 70 {\tiny $\pm$ 5} & \textbf{89} {\tiny $\pm$ 3}\\
    \texttt{visual-antmaze-medium-stitch-v0} & 73 {\tiny $\pm$ 2} & \textbf{91} {\tiny $\pm$ 4} & 65 {\tiny $\pm$ 8} & \textbf{89} {\tiny $\pm$ 2}\\
    \texttt{visual-antmaze-large-navigate-v0} & 66 {\tiny $\pm$ 6} & 75 {\tiny $\pm$ 10} & 38 {\tiny $\pm$ 3} & \textbf{87} {\tiny $\pm$ 5}\\
  \bottomrule
  \end{tabular}
  }
\end{table}

\subsection{Latent Action Space Analysis}
\label{apdx:res:analysis}

We provide event definitions for our \texttt{cube-single-play} latent action space analysis in Sec.~\ref{exp:analysis}.

We define four manipulation events on $K$-step transitions $(s_t, s_{t+K})$. Each event is a rule on the gripper-cube contact, the
gripper opening, and the gripper and cube positions:

\textbf{Reach:} the open gripper moves toward the cube without touching it, and the cube stays still.\\
\textbf{Grasp:} the gripper starts away from the cube and ends holding it, with the cube on the table.\\
\textbf{Lift:} the gripper holds the cube throughout and raises it off the table.\\
\textbf{Release:} the gripper starts holding a cube on the table and ends open and away from it.

The events are mutually exclusive. We score a transfer as successful when the
transition decoded from the transferred latent action satisfies the same rule.

\begin{figure}[ht!]
\begin{center}
\centerline{\includegraphics[width=0.9\textwidth]{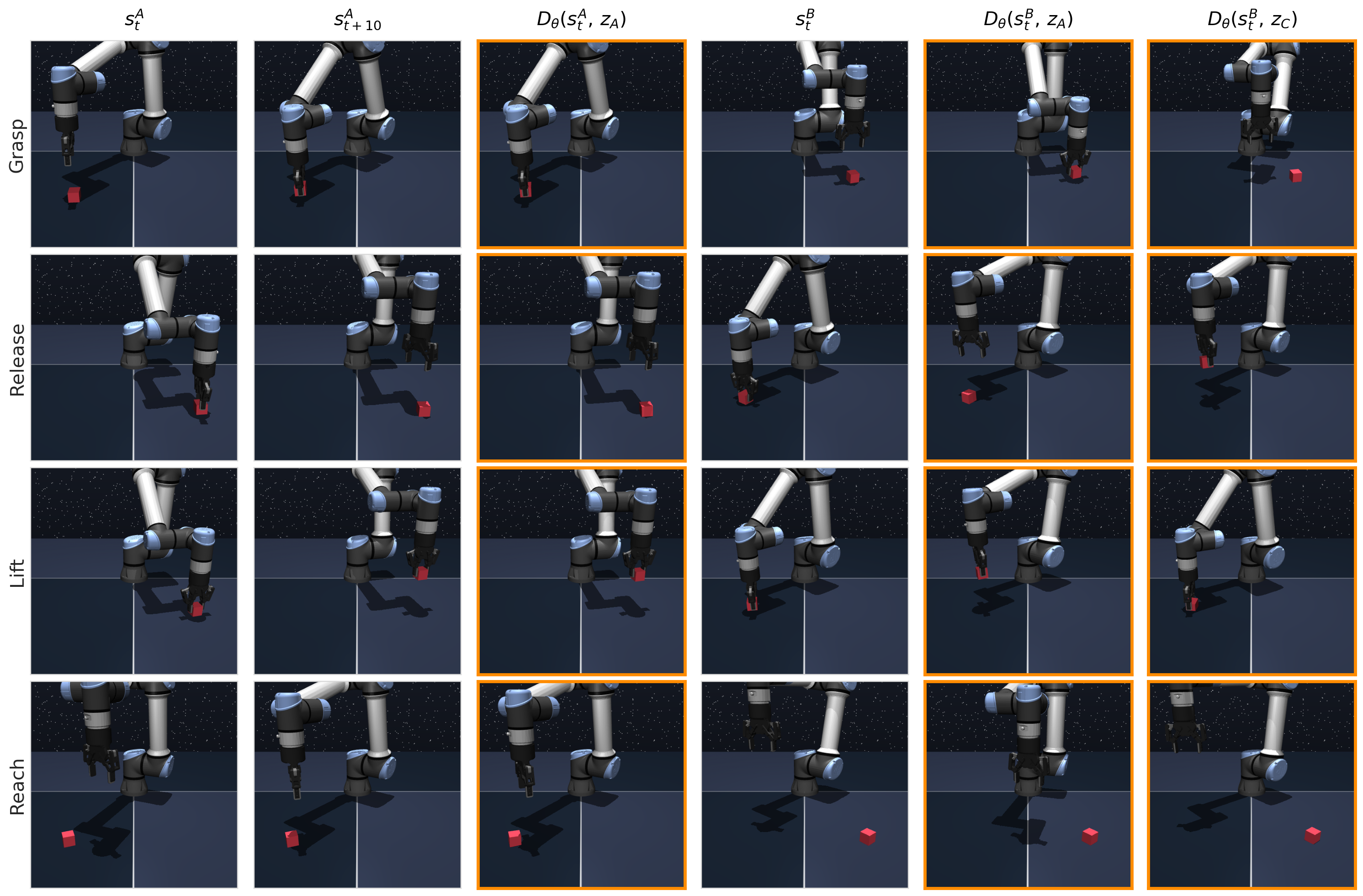}}
\vspace{-1.5em}
\end{center}
\caption{\textbf{Temporally-extended Latent Action Transfer}; \texttt{cube-single-noisy}. Each row applies the latent action $z_A$ inferred from state transition $A=(s^A_t, s^A_{t+10})$ to both $s^A_t$ and $s^B_t$. $z_C$ is inferred from a transition carrying a different label and confirms that other outcomes are available at $s^B_t$. Description of frames from left to right: $s^A_t$; $s^A_{t+10}$; reconstruction of $s^A_{t+10}$; $s^B_t$; result of applying $z_A$ in $s^B_t$; result of applying $z_C$ in $s^B_t$. Orange borders mark rendered decoder predictions, the remaining frames are rendered dataset states.}
\label{fig:cube_analysis_showcase}
\end{figure}

Fig.~\ref{fig:cube_analysis_stats} presents the statistics of latent action transfer comparing the learned and fixed prior variants. Fig.~\ref{fig:cube_analysis_showcase} presents rendered examples of the Te-LAWM (learned prior) latent action transfer.

\newpage

\subsection{Dataset Size Study}
\label{apdx:res:datasize}

\begin{figure}[ht!]
\begin{center}
\centerline{\includegraphics[width=0.95\textwidth]{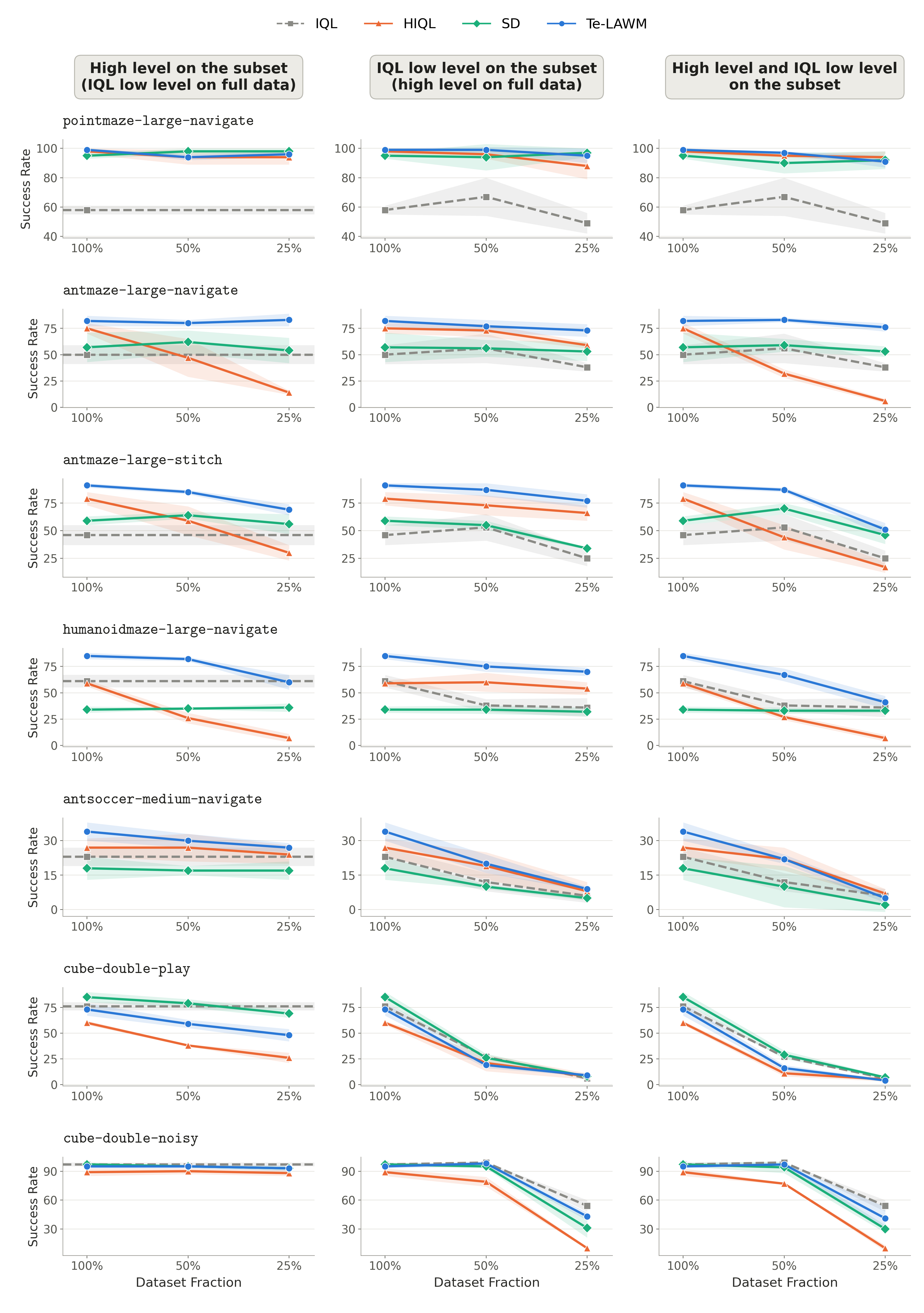}}
\vspace{-1.5em}
\end{center}
\caption{\textbf{Dataset Size Study}. Success rates averaged across $3$ seeds. Shaded regions show one standard deviation. Each method is trained on 100\%, 50\%, or 25\% of the original dataset trajectories, where the 100\% points are the main-table results and are identical in all panels of a task. Rows correspond to tasks and columns vary which component is trained on the subset: only the high level, only the IQL low level, or both.
}
\label{fig:datasize}
\end{figure}

We study the effects of the dataset size on the performance of the hierarchical methods. Each method is trained on 100\%, 50\%, or 25\% of the original dataset trajectories. We evaluate varying the data budget only for the high level, only for the IQL low level and for both. Results are presented in Tab.~\ref{tab:datasize} and in plot format in Fig.~\ref{fig:datasize}.

\textbf{Navigation}: Performance degrades on the hardest tasks when the high level is trained on 25\% of the dataset, which is expected. Te-LAWM is robust to the data budget compared to baselines, maintaining the highest scores on navigation tasks across all settings. HIQL on the other hand, is much less sample-efficient and degrades significantly with lower data budgets. Notably, when the IQL agent is trained on the subset but the high level maintains the full data budget (Fig.~\ref{fig:datasize}, middle column), Te-LAWM displays little to no degradation despite IQL performing significantly worse on the lowest budget. This is a promising result that hints to the potential of Te-LAWM to leverage more abundant action-free data to guide shorter horizon low-level policies (which require action-labeled training data).

\textbf{Manipulation}: the IQL low level is the main bottleneck in the manipulation environments (antsoccer included). Decreasing the IQL training data budget significantly degrades the performance of all methods. In \texttt{cube-double-play} the hierarchical methods perform even worse than the IQL. Based on a qualitative observation of the rollouts, this is due to the IQL policy's inability to follow the subgoals as opposed to bad subgoal-candidate generation or value ranking. When IQL is trained on the full data budget, decreasing the high level budget hurts performance in the \texttt{play} task but not in \texttt{noisy}. This suggests that dataset state coverage may be more important than behavior quality for learning high-level subgoal generators.

\begin{table*}[t!]
\centering
\caption{\textbf{Dataset Size Study}. Success rates averaged across $3$ seeds. Best results up to a standard deviation in each task, setting and data budget are highlighted in \textbf{bold}. Each method is trained on 100\%, 50\%, or 25\% of the original dataset trajectories, where the 100\% columns are the main-table results and are identical in all rows of a task. Rows are grouped by task; within each task, the rows vary which component is trained on the subset: only the high level, only the IQL low level, or both.}
\label{tab:datasize}
\resizebox{\textwidth}{!}{
\begin{tabular}{l *{4}{c >{\columncolor{gray!12}}c >{\columncolor{gray!25}}c}}
\toprule
 & \multicolumn{3}{c}{IQL} & \multicolumn{3}{c}{HIQL} & \multicolumn{3}{c}{SD} & \multicolumn{3}{c}{Te-LAWM} \\
\cmidrule(lr){2-4} \cmidrule(lr){5-7} \cmidrule(lr){8-10} \cmidrule(lr){11-13}
Task & 100\% & 50\% & 25\% & 100\% & 50\% & 25\% & 100\% & 50\% & 25\% & 100\% & 50\% & 25\% \\
\midrule
\multicolumn{13}{l}{\texttt{pointmaze-large-navigate}} \\
  \quad Subset high level & 58{\tiny$\pm$3} & -- & -- & \textbf{98}{\tiny$\pm$2} & \textbf{94}{\tiny$\pm$5} & \textbf{94}{\tiny$\pm$5} & 95{\tiny$\pm$2} & \textbf{98}{\tiny$\pm$2} & \textbf{98}{\tiny$\pm$2} & \textbf{99}{\tiny$\pm$1} & 94{\tiny$\pm$2} & \textbf{96}{\tiny$\pm$2} \\
  \quad Subset IQL & 58{\tiny$\pm$3} & 67{\tiny$\pm$13} & 49{\tiny$\pm$7} & \textbf{98}{\tiny$\pm$2} & \textbf{96}{\tiny$\pm$3} & \textbf{88}{\tiny$\pm$9} & 95{\tiny$\pm$2} & \textbf{94}{\tiny$\pm$9} & \textbf{97}{\tiny$\pm$3} & \textbf{99}{\tiny$\pm$1} & \textbf{99}{\tiny$\pm$2} & \textbf{95}{\tiny$\pm$5} \\
  \quad Subset both & 58{\tiny$\pm$3} & 67{\tiny$\pm$13} & 49{\tiny$\pm$7} & \textbf{98}{\tiny$\pm$2} & 95{\tiny$\pm$1} & \textbf{94}{\tiny$\pm$4} & 95{\tiny$\pm$2} & \textbf{90}{\tiny$\pm$7} & \textbf{92}{\tiny$\pm$6} & \textbf{99}{\tiny$\pm$1} & \textbf{97}{\tiny$\pm$1} & \textbf{91}{\tiny$\pm$4} \\
\midrule
\multicolumn{13}{l}{\texttt{antmaze-large-navigate}} \\
  \quad Subset high level & 50{\tiny$\pm$9} & -- & -- & 75{\tiny$\pm$5} & 47{\tiny$\pm$18} & 14{\tiny$\pm$2} & 57{\tiny$\pm$14} & 62{\tiny$\pm$11} & 54{\tiny$\pm$12} & \textbf{82}{\tiny$\pm$5} & \textbf{80}{\tiny$\pm$3} & \textbf{83}{\tiny$\pm$6} \\
  \quad Subset IQL & 50{\tiny$\pm$9} & 56{\tiny$\pm$14} & 38{\tiny$\pm$4} & 75{\tiny$\pm$5} & \textbf{73}{\tiny$\pm$6} & 59{\tiny$\pm$3} & 57{\tiny$\pm$14} & 56{\tiny$\pm$8} & 53{\tiny$\pm$9} & \textbf{82}{\tiny$\pm$5} & \textbf{77}{\tiny$\pm$6} & \textbf{73}{\tiny$\pm$6} \\
  \quad Subset both & 50{\tiny$\pm$9} & 56{\tiny$\pm$14} & 38{\tiny$\pm$4} & 75{\tiny$\pm$5} & 32{\tiny$\pm$4} & 6{\tiny$\pm$2} & 57{\tiny$\pm$14} & 59{\tiny$\pm$6} & 53{\tiny$\pm$5} & \textbf{82}{\tiny$\pm$5} & \textbf{83}{\tiny$\pm$2} & \textbf{76}{\tiny$\pm$4} \\
\midrule
\multicolumn{13}{l}{\texttt{antmaze-large-stitch}} \\
  \quad Subset high level & 46{\tiny$\pm$9} & -- & -- & 79{\tiny$\pm$6} & 59{\tiny$\pm$13} & 30{\tiny$\pm$7} & 59{\tiny$\pm$4} & 64{\tiny$\pm$3} & 56{\tiny$\pm$9} & \textbf{91}{\tiny$\pm$2} & \textbf{85}{\tiny$\pm$2} & \textbf{69}{\tiny$\pm$5} \\
  \quad Subset IQL & 46{\tiny$\pm$9} & 53{\tiny$\pm$12} & 25{\tiny$\pm$7} & 79{\tiny$\pm$6} & 73{\tiny$\pm$9} & 66{\tiny$\pm$7} & 59{\tiny$\pm$4} & 55{\tiny$\pm$4} & 34{\tiny$\pm$1} & \textbf{91}{\tiny$\pm$2} & \textbf{87}{\tiny$\pm$6} & \textbf{77}{\tiny$\pm$6} \\
  \quad Subset both & 46{\tiny$\pm$9} & 53{\tiny$\pm$12} & 25{\tiny$\pm$7} & 79{\tiny$\pm$6} & 44{\tiny$\pm$11} & 17{\tiny$\pm$5} & 59{\tiny$\pm$4} & 70{\tiny$\pm$5} & \textbf{46}{\tiny$\pm$8} & \textbf{91}{\tiny$\pm$2} & \textbf{87}{\tiny$\pm$2} & \textbf{51}{\tiny$\pm$6} \\
\midrule
\multicolumn{13}{l}{\texttt{humanoidmaze-large-navigate}} \\
  \quad Subset high level & 61{\tiny$\pm$6} & -- & -- & 59{\tiny$\pm$3} & 26{\tiny$\pm$5} & 7{\tiny$\pm$4} & 34{\tiny$\pm$3} & 35{\tiny$\pm$1} & 36{\tiny$\pm$4} & \textbf{85}{\tiny$\pm$3} & \textbf{82}{\tiny$\pm$2} & \textbf{60}{\tiny$\pm$7} \\
  \quad Subset IQL & 61{\tiny$\pm$6} & 38{\tiny$\pm$6} & 36{\tiny$\pm$9} & 59{\tiny$\pm$3} & 60{\tiny$\pm$9} & 54{\tiny$\pm$6} & 34{\tiny$\pm$3} & 34{\tiny$\pm$4} & 32{\tiny$\pm$4} & \textbf{85}{\tiny$\pm$3} & \textbf{75}{\tiny$\pm$5} & \textbf{70}{\tiny$\pm$4} \\
  \quad Subset both & 61{\tiny$\pm$6} & 38{\tiny$\pm$6} & \textbf{36}{\tiny$\pm$9} & 59{\tiny$\pm$3} & 27{\tiny$\pm$3} & 7{\tiny$\pm$3} & 34{\tiny$\pm$3} & 33{\tiny$\pm$3} & 33{\tiny$\pm$2} & \textbf{85}{\tiny$\pm$3} & \textbf{67}{\tiny$\pm$6} & \textbf{41}{\tiny$\pm$6} \\
\midrule
\multicolumn{13}{l}{\texttt{antsoccer-medium-navigate}} \\
  \quad Subset high level & 23{\tiny$\pm$4} & -- & -- & 27{\tiny$\pm$4} & \textbf{27}{\tiny$\pm$6} & \textbf{24}{\tiny$\pm$4} & 18{\tiny$\pm$5} & 17{\tiny$\pm$2} & 17{\tiny$\pm$4} & \textbf{34}{\tiny$\pm$4} & \textbf{30}{\tiny$\pm$3} & \textbf{27}{\tiny$\pm$2} \\
  \quad Subset IQL & 23{\tiny$\pm$4} & 12{\tiny$\pm$4} & \textbf{6}{\tiny$\pm$3} & 27{\tiny$\pm$4} & \textbf{19}{\tiny$\pm$6} & \textbf{8}{\tiny$\pm$4} & 18{\tiny$\pm$5} & 10{\tiny$\pm$1} & 5{\tiny$\pm$1} & \textbf{34}{\tiny$\pm$4} & \textbf{20}{\tiny$\pm$4} & \textbf{9}{\tiny$\pm$1} \\
  \quad Subset both & 23{\tiny$\pm$4} & 12{\tiny$\pm$4} & \textbf{6}{\tiny$\pm$3} & 27{\tiny$\pm$4} & \textbf{22}{\tiny$\pm$5} & \textbf{7}{\tiny$\pm$2} & 18{\tiny$\pm$5} & 10{\tiny$\pm$9} & 2{\tiny$\pm$3} & \textbf{34}{\tiny$\pm$4} & \textbf{22}{\tiny$\pm$2} & \textbf{5}{\tiny$\pm$2} \\
\midrule
\multicolumn{13}{l}{\texttt{cube-double-play}} \\
  \quad Subset high level & 76{\tiny$\pm$4} & -- & -- & 60{\tiny$\pm$2} & 38{\tiny$\pm$1} & 26{\tiny$\pm$5} & \textbf{85}{\tiny$\pm$5} & \textbf{79}{\tiny$\pm$4} & \textbf{69}{\tiny$\pm$4} & 73{\tiny$\pm$6} & 59{\tiny$\pm$4} & 48{\tiny$\pm$6} \\
  \quad Subset IQL & 76{\tiny$\pm$4} & \textbf{27}{\tiny$\pm$0} & 6{\tiny$\pm$1} & 60{\tiny$\pm$2} & \textbf{21}{\tiny$\pm$8} & \textbf{8}{\tiny$\pm$3} & \textbf{85}{\tiny$\pm$5} & \textbf{26}{\tiny$\pm$4} & \textbf{8}{\tiny$\pm$1} & 73{\tiny$\pm$6} & 19{\tiny$\pm$3} & \textbf{9}{\tiny$\pm$1} \\
  \quad Subset both & 76{\tiny$\pm$4} & \textbf{27}{\tiny$\pm$0} & \textbf{6}{\tiny$\pm$1} & 60{\tiny$\pm$2} & 11{\tiny$\pm$3} & \textbf{5}{\tiny$\pm$2} & \textbf{85}{\tiny$\pm$5} & \textbf{29}{\tiny$\pm$4} & \textbf{7}{\tiny$\pm$1} & 73{\tiny$\pm$6} & 16{\tiny$\pm$3} & 4{\tiny$\pm$1} \\
\midrule
\multicolumn{13}{l}{\texttt{cube-double-noisy}} \\
  \quad Subset high level & \textbf{97}{\tiny$\pm$2} & -- & -- & 89{\tiny$\pm$4} & 90{\tiny$\pm$3} & 88{\tiny$\pm$3} & \textbf{97}{\tiny$\pm$2} & \textbf{95}{\tiny$\pm$1} & \textbf{93}{\tiny$\pm$2} & \textbf{95}{\tiny$\pm$2} & \textbf{95}{\tiny$\pm$2} & \textbf{93}{\tiny$\pm$3} \\
  \quad Subset IQL & \textbf{97}{\tiny$\pm$2} & \textbf{99}{\tiny$\pm$0} & \textbf{54}{\tiny$\pm$6} & 89{\tiny$\pm$4} & 79{\tiny$\pm$5} & 10{\tiny$\pm$1} & \textbf{97}{\tiny$\pm$2} & 95{\tiny$\pm$2} & 31{\tiny$\pm$10} & \textbf{95}{\tiny$\pm$2} & \textbf{98}{\tiny$\pm$2} & 43{\tiny$\pm$4} \\
  \quad Subset both & \textbf{97}{\tiny$\pm$2} & \textbf{99}{\tiny$\pm$0} & \textbf{54}{\tiny$\pm$6} & 89{\tiny$\pm$4} & 77{\tiny$\pm$1} & 10{\tiny$\pm$3} & \textbf{97}{\tiny$\pm$2} & \textbf{94}{\tiny$\pm$6} & 30{\tiny$\pm$4} & \textbf{95}{\tiny$\pm$2} & 97{\tiny$\pm$1} & 41{\tiny$\pm$12} \\
\bottomrule
\end{tabular}}
\end{table*}

\end{document}